\documentclass[letterpaper]{article} 
\usepackage[preprint]{aaai2027}
\usepackage[hyphens]{url}  
\usepackage{graphicx} 
\usepackage{natbib}  
\usepackage{caption} 
\usepackage{algorithm}

\usepackage{newfloat}
\usepackage{listings}
\DeclareCaptionStyle{ruled}{labelfont=normalfont,labelsep=colon,strut=off} 
\floatstyle{ruled}
\newfloat{listing}{tb}{lst}{}
\floatname{listing}{Listing}

\usepackage{booktabs}

\usepackage{amsmath, amsfonts}
\usepackage[inline]{enumitem}
\DeclareMathOperator{\VCDim}{VCDim}
\usepackage{algpseudocode}
\usepackage{dsfont}
\usepackage{subcaption}
\usepackage{nameref}
\usepackage{amsthm}
\newtheorem{lemma}{Lemma}

\title{Efficient Online Decision Trees with Rademacher Bounds}
\author{
    Kirsten K\"obschall\textsuperscript{\rm 1}\corresponding,
    Sebastian Buschj\"ager\textsuperscript{\rm 2},
    Sascha M\"ucke\textsuperscript{\rm 2},
    Lisa Hartung\textsuperscript{\rm 1},
    Stefan Kramer\textsuperscript{\rm 1}
}
\affiliations{
    \textsuperscript{\rm 1}Johannes Gutenberg University Mainz, Germany\\
    \textsuperscript{\rm 2}TU Dortmund University, Germany\\
    koebschall@uni-mainz.de
}

\begin{document}

\maketitle

\begin{abstract}
Decision trees provide an efficient and interpretable approach to non-stationary data streams, but maintaining accuracy under tight time constraints remains challenging.
Existing streaming methods rely mostly on heuristic impurity measures and the Hoeffding inequality to trigger splits, ignoring model size and thereby producing excessively deep trees with slow runtime performance.
We propose Online Rademacher Trees (ORT), a streaming algorithm that integrates a data-dependent estimate of the Rademacher complexity of binary decision trees into the split decision process.
At each arrival of a new instance, ORT evaluates a split by computing an upper bound on the expected generalization error that combines an estimator of (i) the empirical error and (ii) the Rademacher complexity of the tree after the split. 
A split is performed only when the bound decreases, providing a principled, complexity-aware criterion for structural growth that is motivated by improved generalization guarantees.
Experiments on 18 data streams show that ORT matches baseline accuracy when tree size is unconstrained and achieves the best accuracy per node under explicit size budgets, making it particularly suitable when memory, latency, or interpretability requirements constrain tree growth. ORT statistically outperforms Hoeffding splitting on 10 streams while reducing the number of nodes by a factor of 2.83.
\end{abstract}

\begin{links}
    \link{Code}{https://github.com/kramerlab/OnlineRademacherTree}
\end{links}

\section{Introduction}
Online machine learning aims to maintain models that update continuously from incoming data without retraining on the full history. Besides accuracy, such models must often satisfy constraints on computation, memory, latency, and transparency, making decision trees attractive due to their explicit rule-based structure.
Hoeffding Trees remain a state-of-the-art approach for incremental tree induction from high-speed data streams \cite{Domingos2000,Hulten2001,2005HolmesNaiveBayes,GavaldBifet2009,10.1145/3297280.3297334,10.1007/s10994-025-06906-x}. They process examples in a single pass, maintain sufficient statistics at the leaves, and use a concentration bound to decide when to split.
However, Hoeffding-based splitting can produce unnecessarily large trees \cite{10.1145/3297280.3297334}, increasing memory and inference costs while reducing interpretability. Growth is typically controlled through hyperparameters or later pruning and split-revision strategies \cite{Manapragada2018}. 
The key challenge is therefore to split only when the expected gain justifies the added model complexity.

\begin{figure}[t]
    \centering
    \includegraphics[width=0.7\linewidth]{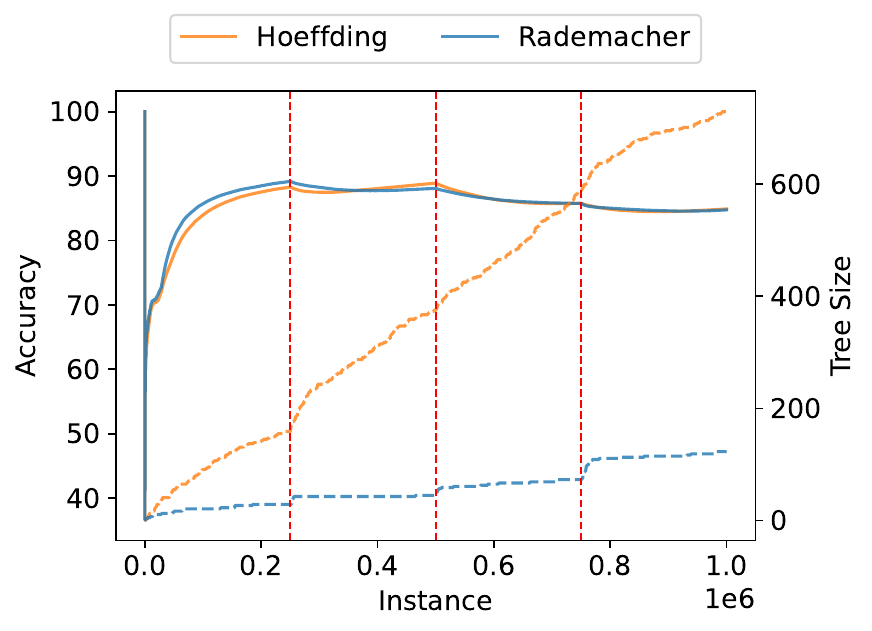}
    \caption{Accuracy (\%, solid lines) and tree size, i.e., number of nodes (dashed lines) over time for Hoeffding and Rademacher splitting on the $\text{AGR}_a$ data stream with abrupt drift (red horizontal dashed lines). The tree size over time is 6 times smaller using Rademacher complexity.}
    \label{fig:over_time_AGRa}
\end{figure}
In this paper, we introduce Online Rademacher Trees (ORT), a streaming algorithm that triggers splits using a principled, complexity-aware criterion derived from generalization bounds.
We derive a generalization bound using an online estimation of the Rademacher complexity of binary decision trees and empirical error estimation to time a split in the evolving data stream.
Finding the optimal decision tree is NP-hard, but generalization error guides an appropriate model size, avoiding excessive tree growth while improving interpretability \cite{feldman2000,piltaver2016} and reducing execution time.
Therefore, the split decision process ensures structural changes only occur when the estimated generalization error decreases.
Our method implicitly balances (i) error reduction and (ii) tree complexity to decrease the generalization error on unseen data from a data stream.
The number of nodes of a tree is significantly reduced under our split mechanism while the accuracy remains quite similar (Fig. \ref{fig:over_time_AGRa}).
To summarize, our contributions are the following:
\begin{enumerate}
    \item We introduce ORT, which triggers splits only when the estimated generalization error decreases, using data-dependent Rademacher complexity bounds.
    \item We derive an online estimate of the Rademacher complexity for binary decision trees.
    \item ORT achieves competitive accuracy with fewer nodes and lower runtime, and performs particularly well under tree-size constraints and in ensembles.
\end{enumerate}
We review related work next, then present preliminaries, our method, and experiments.

\section{Related Work}\label{sec:relatedwork}
Stream learning demands highly efficient algorithms capable of real-time processing under strict memory constraints.
Decision trees dominate this space due to their interpretability and low latency.
Hoeffding tree (HT) \cite{Domingos2000} pioneered statistical guarantees for online splits via the Hoeffding bound to determine the number of examples required at each node to choose a split with high confidence.
Extremely Fast Decision Trees (EFDT) \cite{Manapragada2018} extend HTs by allowing split revision, while Hoeffding Adaptive Trees (HAT) \cite{GavaldBifet2009} integrate drift detection to replace outdated subtrees.
Option nodes \cite{10.1007/978-3-540-76928-6_11} defer split decisions by maintaining multiple candidates, and regression variants, such as model trees \cite{Ikonomovska2011}, adapt the same principle to continuous targets with split evaluations based on, e.g., variance or error reduction. 
Regularizations of Hoeffding Trees are known to avoid unnecessary growth by constraining when and how splits are performed. For example, Strict Very Fast Decision Trees (SVFDT) \cite{COSTA201822} enforce tighter control over splitting by requiring sufficient statistical certainty, a minimum number of instances at leaf nodes, and feature relevance before a split is allowed. Similarly, Regularized HT \cite{10.1145/3297280.3297334} introduces a penalty for incorporating new features in splits and leverages information from previous splits along a branch to ensure that any observed gain justifies the creation of a new node.
Losing et al. \cite{8594853} employ local statistics to predict the split-time in the tree to minimize the number of split attempts.
Rutkowski et al. \cite{Rutkowski2013} criticized the use of the Hoeffding bound to determine the smallest number of samples needed at a leaf to select a splitting attribute and suggested using the McDiarmid bound. 
However, their empirical evaluation was limited in scope and did not demonstrate superior performance, and crucially, to the best of our knowledge, subsequent applications of McDiarmid-based splitting criteria have remained sparse, with only one work \cite{Rezaei2017} using the Gini impurity measure.
However, none of these methods explicitly penalize tree complexity or take data complexity into account.
In batch learning, pessimistic pruning bounds true error using the VC-dimension and uniform convergence analysis \cite{Mansour1997PessimisticDT}, yet no streaming tree method explicitly incorporates such complexity-aware guarantees.
Recent work benefits from a finer notion of complexity, the Rademacher complexity, for designing new approaches for learning kernels \cite{NIPS2013_f91e24df}, batch reinforcement learning \cite{pmlr-v139-duan21a}, or adversarial attacks \cite{pmlr-v97-yin19b}.
Randomized approaches for tree splitting, like extremely randomized trees \cite{Geurts2006:RandomizedTrees} and Mondrian forests \cite{pmlr-v51-lakshminarayanan16}, reduce variance by selecting candidate splits independently of the data distribution and, therefore, enable efficient tree construction.
Rakhlin et al. \cite{SequentialComplexities2015} use sequential Rademacher complexity as a theoretical tool to characterize online learnability and regret.
Our work bridges these gaps: We extend Hoeffding for data- and tree-complexity-aware split decisions and introduce a complexity penalty derived from Rademacher complexity.

\section{Preliminaries}\label{sec:preliminaries}
Let $D$ be a probability distribution, $\mathcal{H}$ a hypothesis space, $f: \mathcal{X}\to \mathcal{Y}$ with $\mathcal{Y} = \{-1,1\}$, $d$ features, $m$ the sample size, training data $S=((x_1,y_1),\dots, (x_m, y_m))$, with each $(x_i,y_i)\in \mathcal{X}\times \mathcal{Y}$ randomly picked according to $D$.
Let $\mathcal{L}:\mathcal{H} \times Z \to \mathbb{R}_+$ be a loss function, where $\mathcal{Z}=\mathcal{X}\times\mathcal{Y}$.
In this work, we assume an online learning setting in which $S$ is not available from the beginning, but labeled data points $z\in \mathcal{Z}$ arrive sequentially from some data-generating process.
In contrast to offline learning methods, an online model $f$ must be updated every time a new data point arrives and be able to predict at any point in time. At the beginning, $f$ is some initial model.
In statistical learning theory \cite{books/daglib/0033642}, the true error (or generalization error) is defined as $L_D(f) := \underset{z \sim D}{\mathds{E}}\left[\mathcal{L}(f,z) \right]$ and the empirical error over $S$ for all $z_i \in S$ is defined as $L_S(f) := \frac{1}{m} \sum_{i=1}^{m} \mathcal{L}(f,z_i)$.
We aim to find a predictor $f$ that minimizes the generalization error $L_D$, even though the data-generating distribution $D$ is unknown.
Fortunately, the generalization error of a model can be bounded in terms of its Rademacher complexities (cf. \cite{books/daglib/0033642}), which quantifies the rate of uniform convergence.
Intuitively, the Rademacher complexity measures the richness of a model class by asking how strongly it can correlate with arbitrary $\pm 1$ labels on a given dataset $S$.
It yields a tight, data-dependent bound on the generalization error. Before presenting this bound, we first revisit the definition of the Rademacher complexity
\begin{align}
    \mathcal{R}(A) = \frac{1}{m} E_{\sigma \sim {\pm1}} \left[\sup_{f\in\mathcal{F}}\sum_{i=1}^m \sigma_i f(z_i)\right],
\end{align}
where $A = \mathcal{F} \circ S = \{(f(z_1), \dots, f(z_m)): f\in \mathcal{F}\}$ and $\sigma$ be distributed i.i.d. according to $P[\sigma_i=1]=P[\sigma_i=-1]=\frac{1}{2}$.

We now turn to one central role of the Rademacher complexity $\mathcal{R}$, which we leverage in this work to derive generalization bounds (cf. \cite{books/daglib/0033642}). 
Assume that for all $z\in \mathcal{Z}$ and $f\in \mathcal{H}$ we have that $|\mathcal{L}(f,z)| \leq c$, for some $c>0$. Then, with probability of at least $1-\delta$ and for all $f\in \mathcal{H}$:
\begin{align}\label{eq:generalization_bound}
    L_D(f) - L_S(f) \leq 2 \cdot \mathcal{R}(A) + 4c \sqrt{\frac{2\ln{(4 / \delta)}}{m}}.
\end{align}
Further preliminaries on online tree induction and Hoeffding-based splitting are provided in the appendix.
In the next section, we build on this result to develop practical estimators of $\mathcal{R}$ and the resulting generalization bounds.

\section{Online Rademacher Trees}\label{sec:ort}
A split in a decision tree reduces empirical error (e.g., through information gain or Gini index), but increases model complexity, impairing generalization and raising computational costs.
In online settings, where data arrives sequentially, adapting complexity dynamically is essential.
Statistical learning theory formalizes this tradeoff: The Vapnik-Chervonenkis (VC) dimension and Rademacher complexity show excess capacity harms generalization. Rademacher complexity provides data-dependent bounds on the generalization gap (Eq.~\ref{eq:generalization_bound}) for fixed hypothesis classes (e.g., all trees with $n$ internal nodes) \cite{Mitzenmacher2017}.
Thus, splits should balance \begin{enumerate*}[label=(\roman*)]\item \emph{error reduction}, the empirical gain from partitioning data, and \item \emph{complexity cost}, a theoretical penalty from increased capacity.\end{enumerate*}
Minimizing the generalization error means balancing the empirical error and model complexity.
Therefore, we estimate improvements in generalization error when splitting a leaf node using Rademacher complexity estimates and introduce an adaptive algorithm to time splits in online decision trees.
Let $f$ be a binary decision tree in an online setting.

\subsection{Theoretical Foundations}
The key question now becomes how to compute the Rademacher complexity of an (online) tree, as the computation of the empirical Rademacher complexity is NP-hard \cite{10.5555/3360093}. However, it can be bounded by the VC-Dimension of $f$ \cite{Mitzenmacher2017} as
\begin{align} \label{eq:rademacher_vc_bound}
    \mathcal{R}(A) \leq \sqrt{\left(2\cdot \VCDim(f)\ln{(m)}\right)/m}.
\end{align}
The exact VC-Dimension of a decision tree is unknown. While Aslan et al. \cite{5291847} conducted an exhaustive search to compute the VC-Dimension of trees with depth up to four, no general formula has been stated.
Hence, we must rely on existing upper bounds.
Leboeuf et al. \cite{10.5555/3495724.3497246} introduced the concept of partition for binary decision trees on real-valued features and related it to the VC-dimensions. They are able to show that the VC-dimension of a binary decision tree with $n$ internal nodes on examples of $d$ real-valued features is of order $\mathcal{O} (n \log{(n\cdot d)})$. In other words,
\begin{align} \label{eq:vc_tree}
    \VCDim(f) \leq C \cdot n \log{(n\cdot d)},
\end{align}
where $\VCDim(f) \geq 0$, $C>0$ a fixed constant.

Direct computations of $\mathcal{R}$ are intractable, since they require repeatedly solving a supremum over a large or infinite hypothesis class and storing the entire sample, which is incompatible with the data stream setting.
We therefore consider the following estimator for $\mathcal{R}(A)$ from Eq. \ref{eq:rademacher_vc_bound}:
\resizebox{\linewidth}{!}{%
\begin{minipage}{\linewidth}
    \begin{align}
        \sqrt{\frac{2 \VCDim(f)\ln{(m)}}{m}} \overset{Eq. \ref{eq:vc_tree}}{\leq} \sqrt{\frac{2  C n \log{(n d)} \ln{(m)}}{m}}
    \end{align}
\end{minipage}%
}
We revisit this estimation in \nameref{subsec:ort} section with the goal of further reducing the generalization error. Accordingly, we denote $\hat{\mathcal{R}}$ as the \textit{asymptotic} Rademacher complexity\footnote{In a different context, Buschj\"ager and Morik \cite{buschjäger2021doubledescentrandomforests} proposed an alternative approximation of the Rademacher complexity to analyze the bias-variance trade-off for random forests.}, defined as
\begin{align}\label{eq:asypRademacher}
    \hat{\mathcal{R}}(A) := \sqrt{\left(2  C n \log{(n d)} \ln{(m)}\right)/m}.
\end{align}
\noindent
Minimizing an upper bound on $\mathcal{R}$ allows us to implicitly minimize $\mathcal{R}$ itself, which we exploit in the following sections.

\subsection{Practical Estimation of $\mathcal{R}$ and $L_S$}\label{subsec:ort}
To turn the above insights into an actionable algorithm, we assume we have already built a tree $T$ with a classification function $f_T$ induced by $T$ on $m$ samples with loss $L_S(f_T)$ and $n$ internal nodes. 
The generalization bound from Eq. \ref{eq:generalization_bound} can be estimated by $\hat{\mathcal{R}}$ as
\begin{align}\label{eq:beforesplitbound}
    L_D(f_T) - L_S(f_T) \leq 2 \cdot \hat{\mathcal{R}}(A) + \underbrace{4c \sqrt{\frac{2\ln{(4 / \delta)}}{m}}}_{=:\hat{c}_{\delta,m}},
\end{align}
where $c$ is some constant and $\delta$ a confidence parameter, as defined in \nameref{sec:preliminaries}.
A new data item $z_{m+1}$ arrives, i.e., $S' = S \cup \{z_{m+1}\}$, and $z_{m+1}$ is routed to a leaf node $l$. 
Set $m' = m+1$.
The core principle is to accept a \emph{split only if it results in a lower estimated generalization error}; otherwise, the split is rejected.

Now we consider splitting on $l$ and compute an upper bound on the generalization error.
Because we operate in a data stream setting where storing all observations is assumed to be infeasible, we cannot recompute the empirical error from scratch. Instead, the empirical error in the case of splitting $l$ given the new tree structure $T'$ must be estimated.
First, we approximate $L_{S'}$. To this end, we compute the expected leaf-level improvement
\begin{align}\label{eq:local_loss_improvement}
    \Delta L_{S'}(f_{T'}) = L_{S', \text{split}}(f_{T'}) - L_{S', \text{leaf}}(f_{T}),
\end{align}
and
\begin{equation}\label{eq:split_leaf_risk}
{\footnotesize L_{S',\text{split}}(f_{T'}) = \left(\frac{N_{l_1}}{N_l} \right) \cdot L_{S', l_1}(f_{T'}) + \left( \frac{N_{l_2}}{N_l} \right) \cdot L_{S',l_2}(f_{T'})},
\end{equation}
where $l_1$ and $l_2$ are the potential children of $l$, $N_l=N_{l_1} + N_{l_2}$ the number of samples seen in $l$, $N_{l_1}$, $N_{l_2}$ the number of samples distributed to $l_1$ and $l_2$, respectively.
The expected empirical errors $L_{S', l_2}$ and $L_{S', l_2}$ of $l_1$ and $l_2$, respectively, can be computed directly based on the class counts (or sufficient statistics) each leaf maintains. 
The empirical risk after the candidate split can then be written as
\begin{align}\label{eq:emp_risk_split}
     L_{S'}(f_{T'}) = L_{S'}(f_{T}) + \frac{N_l}{m'} \Delta L_{S'}(f_{T'}).
\end{align}
We provide the proof of Eq. \ref{eq:emp_risk_split} in the appendix.
The upper bound on the Rademacher complexity also changes if we might have changed the tree structure by adding one internal node, denoted by $n'=n+1$. Therefore, $\mathcal{R}$ after a split ($\mathcal{R}(A'_{\text{split}})$) is upper bounded by
\begin{align}
     \hat{\mathcal{R}}(A'_{\text{split}}) := \sqrt{\frac{2\cdot  C \cdot n' \log{(n'\cdot d)} \ln{(m')}}{m'}},
\end{align}
where $A'_{\text{split}} = \{ (f_{T'}(z_1), \dots, f_{T'}(z_m), f_{T'}(z_{m+1}) \}$.
To summarize, we split only if
\begin{align}\label{eq:finalsplitformula}
    L_{S'}(f_{T}) + 2 \cdot \hat{\mathcal{R}}(A')  &> L_{S'}(f_{T'}) + 2 \cdot \hat{\mathcal{R}}(A'_{\text{split}}),
\end{align}
i.e., the generalization error improves after splitting. Figure \ref{fig:splitscenario} in the appendix illustrates the evaluation process after the arrival of $z_{m+1}$, including the decision of whether to perform a split.
Note that $\hat{c}_{\delta,m'}$ remains unchanged under a split and therefore cancels out in Eq. \ref{eq:finalsplitformula}. 
Figure~\ref{fig:splitscenario} in the appendix illustrates the evaluation process after the arrival of $z_{m+1}$, including the decision of whether to perform a split. Note that $\hat{c}_{\delta,m'}$ remains unchanged under a candidate split and therefore cancels from the comparison. 

\subsection{Algorithm}
\begin{algorithm}[t]
\caption{Online Rademacher Trees (ORT)}
\label{alg:ort}

    \begin{algorithmic}[1]
    \State {\bfseries Input:} Tree $T$, regularization $C$
    \State Initialize tree $T$ with a single root leaf
        \For{each incoming example $(x_t, y_t)$ in stream}
            \State $m \gets m + 1$
            \State $\hat y_t \gets T.\text{predict}(x_t)$ \algorithmiccomment{Prediction for evaluation}
            \State Update empirical error $L_{S}(f_T)$        
            \State $l \gets T.\text{get\_leaf}(x_t)$
            \State $l.\text{update\_leaf}(x_t,y_t)$ \algorithmiccomment{Update sufficient statistics}
            \State $s^* \gets T.\text{bestSplit(l)}$ \algorithmiccomment{Evaluate split at leaf $l$}
            \If{$T.\text{shouldSplit($s^*$)}$} \algorithmiccomment{Hoeffding test (Alg.~\ref{alg:shouldSplit})}
                \State  Leaf-level improvement: $\Delta L_{S'}$ (Eq. \ref{eq:local_loss_improvement})
                \State  Relaxed empirical risk after splitting:
                 $L_{S'}^{\text{relax}}(f_{T'}) \gets \frac{m'-N_l}{m'} L_{S}(f_T) + \frac{N_l}{m'} \Delta L_{S'}(f_{T'})$
                \State  Asymptotic Rademacher complexities:
                \begin{align*}
                    \hat{\mathcal{R}}(A') &\gets \sqrt{\left( 2Cn \log{(nd)} \ln{(m)}\right)/m}\\              
                    \hat{\mathcal{R}}(A'_{\text{split}}) &\gets \sqrt{\left(2C(n+1) \log{((n+1)d)} \ln{(m)}\right)/m}
                \end{align*}
                \State  Compute bound estimates:
                \begin{align*}
                    B_{\text{curr}} &\gets L_{S'}(f_T) + 2\hat{\mathcal{R}}(A') \\
                    B_{\text{split}} &\gets L_{S'}^{\text{relax}}(f_{T'}) + 2\hat{\mathcal{R}}(A'_{\text{split}})
                \end{align*}
                \If{$B_{\text{split}} < B_{\text{curr}}$} \algorithmiccomment{Split if improved} 
                    \State  Split leaf $l$ on feature $s^*$
                    \State  $n \gets n + 1$
                \EndIf
            \EndIf
        \EndFor
    \end{algorithmic}
\end{algorithm}
Algorithm \ref{alg:ort} outlines the proposed one-pass procedure for prediction, updating, and split evaluation.
It takes as input the tree $T$, and a constant $C$ for the Rademacher complexity from Eq. \ref{eq:asypRademacher}. 
We interpret $C$ as a regularization parameter, as it directly controls the contribution of $\mathcal{R}$ and thereby constrains both the structural complexity of $T$ and the properties of the data $S$. Larger values of $C$ downweight changes in the empirical loss, reducing the incentive for further splits and thus slowing or suppressing tree growth.
For each incoming instance $(x_t,y_t)$, a prediction is evaluated $\hat y_t$ to update leaf node statistics and update the empirical error $L_{S}(f_T)$ (lines 2--7).
At leaf $l$, we first identify the current best split $s^*$ (e.g., according to information gain). If the Hoeffding tree split test indicates that $l$ should split on $s^*$ (line 9), we then evaluate whether this split is expected to reduce the generalization error using the Rademacher criterion (lines 10--14).
In practice, the post-split loss is estimated from limited streaming information and may therefore be noisy. To make the split decision more optimistic, we downweight the current empirical loss by the fraction of samples unaffected by the split, $\frac{m'-N_l}{m'}$, thereby giving more relative weight to the estimated improvement on the affected samples (line 12). Further details are provided in the appendix.
The Hoeffding test provides statistical confidence for a candidate split, while our Rademacher criterion assesses its expected impact on generalization. 
To compute line 14, the empirical error $L_{S}(f_T)$ must be maintained in memory. This quantity can be updated using an adaptive windowing approach such as ADWIN, which requires a window length $W$ with $\mathcal{O}(W)$ memory and update time \cite{ADWIN2007}.
In addition, both the split evaluation and the Rademacher estimate can be computed in  $\mathcal{O}(1)$ time using  $\mathcal{O}(1)$ memory.
A step-by-step numerical example of the split evaluation is provided in the appendix.
In the next section, we analyze how ORT prevents premature growth, thereby limiting the size of the tree, reducing traversal depth and runtime, and lowering memory consumption.

\section{Experiments}\label{sec:experiments}
We study the performance of Online Rademacher trees in terms of prediction, drift adaptation, and complexity.
We evaluate ORT in comparison to Hoeffding tree (HT) with various split mechanisms (see Appendix for more details), regularized Hoeffding tree (Regularized) \cite{10.1145/3297280.3297334}, Hoeffding Adaptive tree (HAT), and as a base learner in an ensemble algorithm, using streaming random patches \cite{SRP2019}, from the library CapyMOA \cite{gomes2025capymoaefficientmachinelearning}.
In our experiments, we focus on different split mechanisms and therefore analyze multiple criteria to assess the advantages and disadvantages of each.
Specifically, we consider the following mechanisms to decide when to split a leaf node $l$:
\begin{description}
    \item[Random$_{p_r}$] Split with probability $p_r$ whenever $l$ sees a new sample
    \item[Interval$_i$] Split when $l$ has seen exactly $i$ samples
    \item[Hoeffding$_{c_h}$] Split according to the Hoeffding inequality~\cite{Domingos2000} with confidence $c_h$\footnote{Hoeffding- and McDiarmid-based splitting are detailed in the appendix.}
    \item[McDiarmid$_{c_m}$] Split according to the McDiarmid inequality~\cite{Rutkowski2013} with confidence $c_m$
    \item[Performance$_{p_p}$] Split if the estimated error $L_s(f_T)$ is smaller than estimated error at $l$, i.e., $L_{S,l}(f_T)$ (plus some fixed error tolerance, e.g., of $0.01$) or with probability $p_p$
    \item[Rademacher$_{C}$] Split according to Algorithm\ref{alg:ort}.
\end{description}
We employ 18 classification data streams (binary and multiclass; Table \ref{table:datasets} in the appendix), 8 are purely synthetic, 6 are large real-world data streams, and 4 are high-dimensional data sets (all used in various literature \cite{2013PAW, CAND2022}) across five random repetitions.
We performed a hyperparameter search over $p_r \in \{0.1,0.3,0.5\}$, $i \in \{200,500,1000\}$, $c_h \in \{10^{-8},10^{-7},10^{-6}\}$, $c_m \in \{0.005,0.01,0.05\}$\footnote{The original work \cite{Rutkowski2013} recommends values this range, which is notably larger than the values commonly used for Hoeffding trees. In our experiments, smaller values were not reached by the splitting criterion; see appendix for details.}, $p_p \in \{0.001,0.01,0.05\}$, and $C \in \{1,5,10,20,50,100\}$, selecting the best overall configuration for each method. The resulting settings were $p_r=0.3$, $i=500$, $c_h=10^{-7}$, $c_m=0.05$, $p_p=0.001$ with an error tolerance of $0.01$, and $C=5$. Further sensitivity analyses are provided in Figures \ref{fig:significances} and \ref{fig:ablationstudyRadeC} and \nameref{subsec:singletree} and \nameref{subsec:ablationstudy} sections.
For Regularized HT, we follow the default settings described in the original work, with $\omega = 0.5$ and max regularization.
We implement the algorithm in Java using the MOA framework and conduct the experimental evaluation in Python using CapyMOA.
All experiments were conducted on CPU-only compute nodes equipped with AMD EDYC 7713 processors.

\subsection{Single Tree Performance}\label{subsec:singletree}
\begin{table}[t]
    \centering
    \resizebox{\linewidth}{!}{%
        \begin{tabular}{llllllll}
            \toprule
             Method & Random & Interval & Hoeffding & McDiarmid & Performance & Regularized & Rademacher \\
             \midrule
            airlines & 66.926 & 66.725 & 66.972 & 64.402 & 66.929 & 65.819 & \textbf{67.248} \\
            electricity & 81.755 & \textbf{82.393} & 80.566 & 73.362 & 73.362 & 77.498 & 79.714 \\
            kdd99 & \textbf{99.966} & 99.959 & 99.719 & 95.889 & 99.960 & 99.762 & 99.883 \\
            wisdm & 77.243 & \textbf{77.630} & 75.618 & 75.618 & 75.618 & 75.618 & 75.618 \\
            covtype & 86.855 & \textbf{88.243} & 80.579 & 60.521 & 85.393 & 70.366 & 78.800 \\
            nomao & 93.541 & \textbf{93.562} & 92.474 & 86.877 & 86.877 & 92.781 & 90.744 \\
             \midrule
            MR (low dim) & \textbf{2.200} & \textbf{2.200} & 4.000 & 6.500 & 3.900 & 5.400 & 3.800 \\
             \midrule
            AGR$_a$ & 84.855 & 85.222 & 84.897 & 60.544 & \textbf{87.134} & 68.187 & 84.754 \\
            AGR$_g$ & 83.266 & 83.009 & 82.320 & 60.537 & \textbf{85.548} & 68.230 & 80.703 \\
            RBF$_f$ & 37.879 & \textbf{39.031} & 32.292 & 30.009 & 37.563 & 30.850 & 33.933 \\
            RBF$_m$ & 60.641 & \textbf{62.206} & 45.490 & 30.994 & 61.460 & 36.903 & 51.112 \\
            LED$_a$ & 66.275 & 66.996 & 69.032 & 53.964 & \textbf{70.522} & 67.928 & 70.067 \\
            LED$_g$ & 66.584 & 66.785 & 68.652 & 54.022 & \textbf{70.030} & 68.190 & 69.137 \\
            HYP$_f$ & 86.844 & 87.193 & 87.425 & 79.228 & \textbf{90.457} & 84.239 & 86.848 \\
            HYP$_m$ & 86.260 & 86.457 & 86.929 & 84.500 & \textbf{87.719} & 86.817 & 87.623 \\
             \midrule
            MR (synthetic) & 4.000 & 2.857 & 3.571 & 7.000 & \textbf{1.429} & 5.429 & 3.714 \\
             \midrule
            epsilon & 62.400 & 61.276 & 60.740 & 49.963 & 50.645 & 60.835 & \textbf{62.496} \\
            gisette & \textbf{81.583} & 80.350 & 65.483 & 49.217 & 49.217 & 63.650 & 71.450 \\
            sector & 1.809 & 1.653 & \textbf{4.772} & \textbf{4.772} & \textbf{4.772} & \textbf{4.772} & \textbf{4.772} \\
            poker & \textbf{55.371} & 54.127 & 51.847 & 50.116 & 54.535 & 50.833 & 52.600 \\
             \midrule
            MR (high dim) & 3.000 & 4.000 & 4.000 & 5.500 & 5.167 & 4.000 & \textbf{2.333} \\
             \midrule
             \midrule
            MR & 3.167 & \textbf{2.889} & 3.833 & 6.583 & 3.028 & 5.000 & 3.500 \\
            \bottomrule
        \end{tabular}
    }
    \caption{Accuracy across different splitting mechanisms under the information gain criterion. After each block of data streams, the corresponding mean rank (MR) is reported, and the last row presents the mean rank across all 18 data streams. }
    \label{tab:accuracy}
\end{table}
\begin{table}[t]
    \centering
    \resizebox{\linewidth}{!}{%
        \begin{tabular}{llllllll}
            \toprule
             Method & Random & Interval & Hoeffding & McDiarmid & Performance & Regularized & Rademacher \\
             \midrule
            airlines & 739.005 & 847.944 & 209.454 & \textbf{1.000} & 649.618 & 42.126 & 90.321 \\
            electricity & 73.109 & 68.808 & 28.107 & \textbf{1.000} & \textbf{1.000} & 10.598 & 9.359 \\
            kdd99 & 205.622 & 249.894 & 48.370 & \textbf{1.000} & 65.385 & 40.674 & 19.859 \\
            wisdm & 8.875 & 8.506 & \textbf{1.000} & \textbf{1.000} & \textbf{1.000} & \textbf{1.000} & \textbf{1.000} \\
            covtype & 735.691 & 823.954 & 182.872 & \textbf{1.000} & 535.198 & 28.486 & 56.198 \\
            nomao & 37.862 & 35.356 & 13.775 & \textbf{1.000} & \textbf{1.000} & 11.434 & 4.631 \\
             \midrule
            MR (low dim) & 6.400 & 6.600 & 4.000 & \textbf{1.500} & 3.900 & 2.800 & 2.800 \\
             \midrule
            AGR$_a$ & 822.474 & 934.074 & 387.308 & \textbf{1.000} & 720.005 & 8.851 & 60.995 \\
            AGR$_g$ & 917.508 & 1024.941 & 402.624 & \textbf{1.000} & 776.907 & 9.551 & 63.159 \\
            RBF$_f$ & 1339.587 & 1460.198 & 72.980 & \textbf{1.000} & 1116.084 & 36.170 & 151.361 \\
            RBF$_m$ & 1335.591 & 1398.106 & 114.876 & \textbf{1.000} & 1420.256 & 36.491 & 151.226 \\
            LED$_a$ & 1336.942 & 1406.614 & 103.900 & \textbf{1.000} & 716.916 & 54.065 & 88.472 \\
            LED$_g$ & 1334.676 & 1404.684 & 98.438 & \textbf{1.000} & 718.018 & 54.330 & 87.057 \\
            HYP$_f$ & 1336.301 & 1451.612 & 391.316 & \textbf{1.000} & 487.208 & 96.854 & 59.975 \\
            HYP$_m$ & 1333.322 & 1409.179 & 402.463 & \textbf{1.000} & 826.073 & 307.329 & 44.373 \\
             \midrule
            MR (synthetic) & 5.857 & 6.857 & 3.714 & \textbf{1.000} & 5.286 & 2.143 & 3.143 \\
             \midrule
            epsilon & 148.005 & 163.464 & 40.541 & \textbf{1.000} & 1.356 & 38.083 & 23.210 \\
            gisette & 9.576 & 11.045 & 2.315 & \textbf{1.000} & \textbf{1.000} & 2.244 & 2.500 \\
            sector & 10.056 & 10.038 & \textbf{1.000} & \textbf{1.000} & \textbf{1.000} & \textbf{1.000} & \textbf{1.000} \\
            poker & 1366.646 & 1442.752 & 38.069 & \textbf{1.000} & 546.583 & 25.975 & 90.439 \\
             \midrule
            MR (high dim) & 6.333 & 6.667 & 4.000 & \textbf{1.833} & 2.167 & 3.333 & 3.667 \\
             \midrule
             \midrule
            MR & 6.167 & 6.722 & 3.889 & \textbf{1.306} & 4.139 & 2.667 & 3.111 \\
            \bottomrule
        \end{tabular}
    }
    \caption{Average number of nodes across different splitting mechanisms under the information gain criterion reported with the corresponding mean ranks (MR).}
    \label{tab:treesize}
\end{table}
\begin{figure}[ht]
    \centering
    \includegraphics[width=1\linewidth]{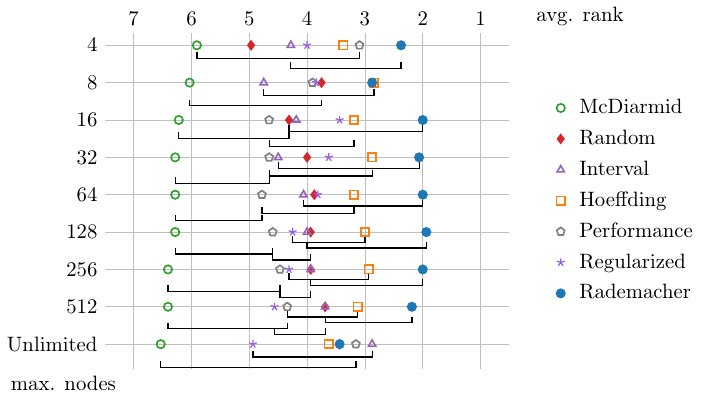}
    \caption{
    Mean accuracy ranks over 18 data streams for varying maximum nodes per tree (y-axis). The first row corresponds to a maximum of 4 nodes allowed. Critical differences are based on the Wilcoxon signed-rank test ($95\%$ confidence) with Holm correction.
    }
    \label{fig:critdd_resources}
\end{figure}
Across all 18 data streams, online Rademacher trees perform better in mean rank under accuracy than Hoeffding and are ranked similarly for the low-dimensional data sets (first block in Table \ref{tab:accuracy}). 
The best accuracies we receive from large trees grown by using interval or random splitting mechanisms.
To explain this, we build on prior work on modified online Mondrian forests \cite{NIPS2017_f80ff32e}, which grow trees with increasing lifetime parameters and use an alternative online update rule, that sufficiently fast-growing trees satisfy simple conditions for consistency, meaning their predictive performance improves as more data arrives.
In our experiments, this explains why random splitting with high split probability and interval splitting with a small interval, both inducing very deep and rapidly growing trees  (cf. Table \ref{tab:treesize}), achieve particularly strong accuracy, as these fast-growing trees are able to refine their partitions and learn increasingly rich structure from larger data streams.
While regularized HT, as shown in prior work \cite{10.1145/3297280.3297334}, reduces the number of nodes at the cost of decreased accuracy, our method improves accuracy while also producing more compact trees.
Cohen’s kappa results are reported in the appendix.
With respect to tree size (measured as the average number of nodes over time) in Table \ref{tab:treesize}, we observe that our method yields smaller trees than Hoeffding splitting, with an average reduction of $2.83$ times the number of nodes.
Moreover, we observe that trees grown under the McDiarmid bound fail to expand, as the split threshold is dominated by a large term for information gain that only becomes smaller as $m \to \infty$ (see appendix for details).
We selected representative hyperparameters for each method and additionally performed statistical tests over a range of hyperparameter settings (Fig. \ref{fig:significances} in the appendix). 
We observe that Rademacher more frequently outperforms Hoeffding in both accuracy and tree size across hyperparameter settings (see appendix).
The joint optimization of accuracy and tree size defines a multi-objective problem.
Figure \ref{fig:critdd_resources} compares mean accuracy ranks across varying tree complexities. Rademacher trees consistently achieve the highest mean rank across all node limits.
For unrestricted tree sizes, interval, random, and performance splitting reach comparable or higher ranks, benefiting from excessive growth to improve accuracy (cf. Tab. \ref{tab:treesize}). In contrast, Rademacher explicitly balances generalization error and model complexity. While different splitting strategies (interval, performance, or McDiarmid) may be preferable depending on the task, Rademacher delivers the best predictive performance under resource constraints.
We report additional comparisons with extremely fast decision tree (EFDT) in the appendix for completeness.
Although the theoretical foundation in \nameref{sec:ort} section is limited to binary classification, our experiments show that our Rademacher argument also works well heuristically for multiclass classification.

\begin{table}[t]
    \centering
    \resizebox{0.8\linewidth}{!}{
        \begin{tabular}{l|ll|ll}
        \toprule
        & \multicolumn{2}{c}{Prediction} & \multicolumn{2}{c}{Training} \\ 
         & Hoeffding & Rademacher & Hoeffding & Rademacher \\
         \midrule
        airlines & 0.0082 & \textbf{0.0075} & 0.0163 & \textbf{0.0110}$^*$ \\
        electricity & 0.0081 & \textbf{0.0061} & 0.0133 & \textbf{0.0087} \\
        kdd99 & \textbf{0.0054} & 0.0081 & \textbf{0.0171} & 0.0205 \\
        wisdm & \textbf{0.0115}$^*$ & 0.0125 & \textbf{0.0167} & 0.0363 \\
        covtype & 0.0102 & \textbf{0.0098} & 0.0198 & \textbf{0.0139}$^*$ \\
        nomao & \textbf{0.0104} & 0.0118 & 0.0556 & \textbf{0.0398}$^*$ \\
        \midrule
        MR (low dim) & 1.60 & \textbf{1.40}  & 1.60 & \textbf{1.40} \\
        \midrule
        AGR$_a$ & 0.0087 & \textbf{0.0034}$^*$ & 0.0097 & \textbf{0.0057}$^*$ \\
        AGR$_g$ & 0.0087 & \textbf{0.0043}$^*$ & 0.0095 & \textbf{0.0061}$^*$ \\
        RBF$_f$ & 0.0081 & \textbf{0.0056}$^*$ & \textbf{0.0115} & 0.0124 \\
        RBF$_m$ & 0.0087 & \textbf{0.0061}$^*$ & 0.0135 & \textbf{0.0114} \\
        LED$_a$ & 0.0094 & \textbf{0.0083} & 0.0131 & \textbf{0.0127} \\
        LED$_g$ & 0.0097 & \textbf{0.0070} & \textbf{0.0097} & 0.0135 \\
        HYP$_f$ & 0.0083 & \textbf{0.0034}$^*$ & 0.0117 & \textbf{0.0056}$^*$ \\
        HYP$_m$ & 0.0084 & \textbf{0.0035}$^*$ & 0.0110 & \textbf{0.0063}$^*$ \\
        \midrule
        MR (synthetic) & 2.00 & \textbf{1.00} & 1.71 & \textbf{1.29} \\
        \midrule
        epsilon & 0.0554 & \textbf{0.0424}$^*$  & 0.3804 & \textbf{0.2784}$^*$ \\
        gisette & \textbf{0.1184}$^*$ & 0.1543  & 1.3984 & \textbf{0.9920}$^*$ \\
        sector & \textbf{141.6559} & 144.9085  & \textbf{150.8624}$^*$ & 291.5280 \\
        poker & \textbf{0.0047} & 0.0052 & 0.0147 & \textbf{0.0115} \\
        \midrule
        MR (high dim) & \textbf{1.33} & 1.67 & 1.67 & \textbf{1.33} \\
        \midrule
        \midrule
        Mean Rank & 1.67 & \textbf{1.33}  & 1.72 & \textbf{1.28} \\
        \bottomrule
        \end{tabular}

    }
    \caption{Average runtime per instance in milliseconds. Best results are in \textbf{bold} and a star ($^*$) indicates statistical significance based on a paired two-sided t-test at a significance level of $0.05$.
    }
    \label{tab:time_single_tree}
\end{table}
Having analyzed the number of nodes, we now turn to the runtime (Table \ref{tab:time_single_tree}). 
All baselines are implemented within the same software package, CapyMOA, using a similar\footnote{The Java implementation differs only in the \textit{shouldSplit()} method. See appendix for more details.} underlying Java implementation, which enables a fair comparison of runtimes.
A smaller tree not only improves interpretability but also leads to faster execution. Consistent with this, Rademacher trees achieve better mean ranks in both prediction and training time.
ORT significantly outperforms HT on 7 data streams in prediction time and on 9 data streams in training time.

\begin{figure}[t]
    \centering
    \begin{subfigure}{\linewidth}
        \centering
        \includegraphics[width=0.48\linewidth]{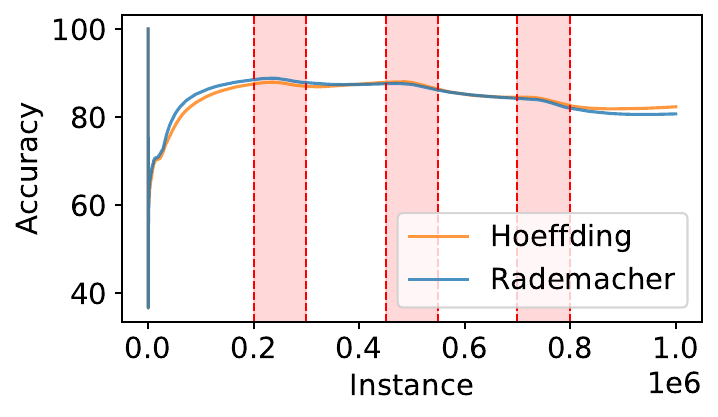}\hfill
        \includegraphics[width=0.48\linewidth]{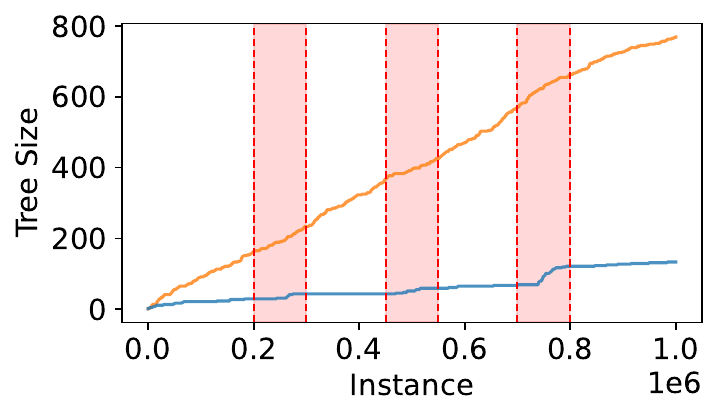}
        \caption{AGR$_g$, gradual drift (red area)}
        \label{subfig:gradualdrift}
     \end{subfigure}
    \begin{subfigure}{\linewidth}
        \centering
        \includegraphics[width=0.48\linewidth]{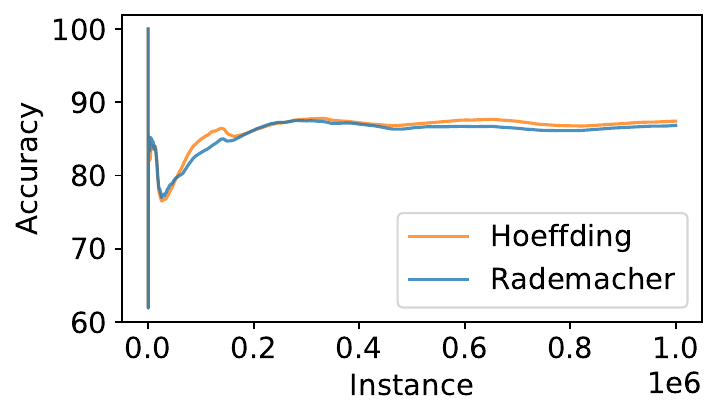}\hfill
        \includegraphics[width=0.48\linewidth]{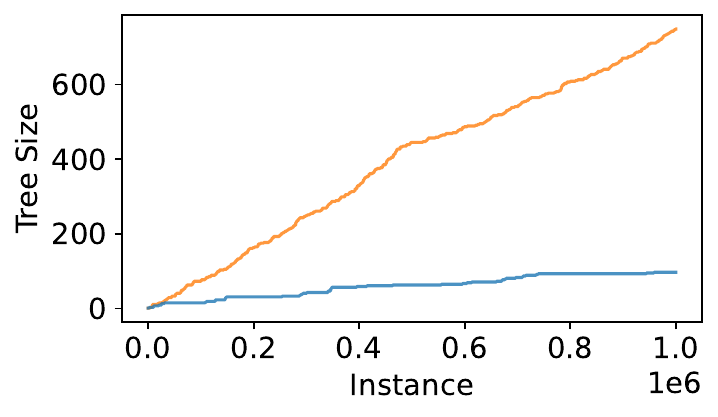}
        \caption{$\text{HYP}_f$, continuous drift}
        \label{subfig:continuousdrift}
     \end{subfigure}
    \begin{subfigure}{\linewidth}
        \centering
        \includegraphics[width=0.48\linewidth]{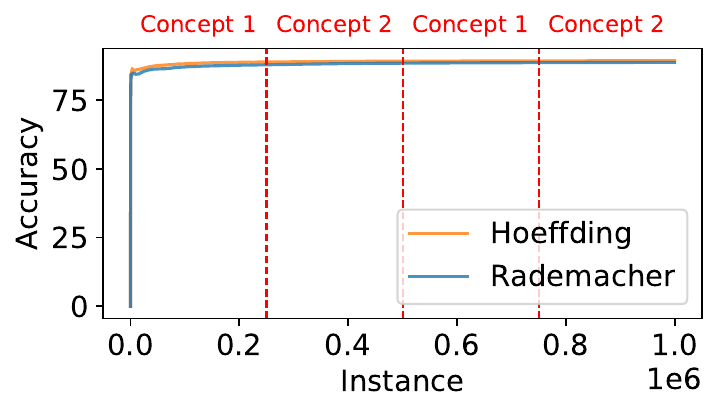}\hfill
        \includegraphics[width=0.48\linewidth]{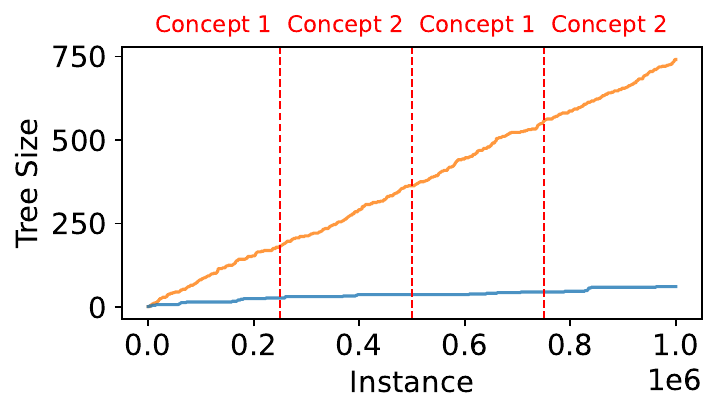}
        \caption{SEA$_r$, recurring drift (red lines)}
        \label{subfig:recurringdrift}
     \end{subfigure}
    \begin{subfigure}{\linewidth}
        \centering
        \includegraphics[width=0.48\linewidth]{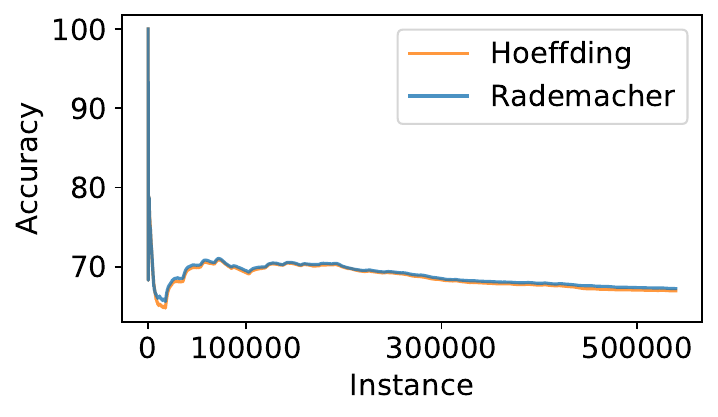}\hfill
        \includegraphics[width=0.48\linewidth]{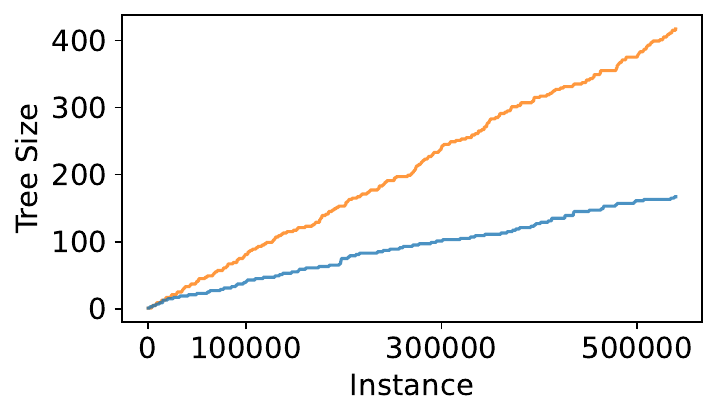}
        \caption{Airlines, real world}
        \label{subfig:realworld}
     \end{subfigure}
     
    \caption{Accuracy and average number of nodes over time for Hoeffding and Rademacher splitting for data streams (a) AGR$_g$ (b) $\text{HYP}_f$, (c) SEA$_r$, and (d) Airlines. SEA$_r$ starts with concept 1, after an abrupt drift at $250,000$ instances, concept 2 appears; then concepts 1 and 2 reappear alternately.}
    \label{fig:over_time}
\end{figure}
We investigated four different drifts: abrupt in Fig. \ref{fig:over_time_AGRa}, and gradual, continuous, recurring, and real-world drifts in Fig. \ref{fig:over_time}.
HT was designed for high-speed data streams while asymptotically approximating batch-tree induction \cite{Domingos2000}, whereas HAT explicitly adapts to concept drift \cite{GavaldBifet2009}. Figure~\ref{fig:ablationstudy-strategy} shows that, within HAT, ORT produces smaller trees than HT. We next analyze their growth under drift without an explicit adaptation mechanism.
We observe that the accuracy remains stable even after drifts, with both Rademacher and Hoeffding splitting exhibiting comparable recovery behavior (see in particular Fig.~\ref{subfig:gradualdrift}). 
More informative, however, is the evolution of tree complexity.
For both methods, the number of nodes increases over time and in response to drift. Under abrupt and gradual drift, this occurs as a sudden step, whereas under continuous drift (Fig.~\ref{subfig:continuousdrift}) and on real-world data (Fig.~\ref{subfig:realworld}) the growth is more progressive.
Recurring concept drift, i.e., repeated reappearance of previously observed concepts over time, is shown in Figure~\ref{subfig:recurringdrift}. 
This setting confirms earlier observations that the accuracy remains stable after each drift or recovers quickly.
Notably, the tree size for the Rademacher tree does not keep growing as it does for the Hoeffding tree: after the first recurrence at $500,000$ instances and again at $750,000$ instances, it shows little to no further growth.
Overall, both methods adapt effectively to distributional changes, while Rademacher trees consistently maintain a significantly flatter tree structure with fewer nodes.

\subsection{Ablation Study}\label{subsec:ablationstudy}
\begin{figure}[t]
    \centering
    \begin{subfigure}{0.48\linewidth}
        \centering
        \includegraphics[width=\linewidth]{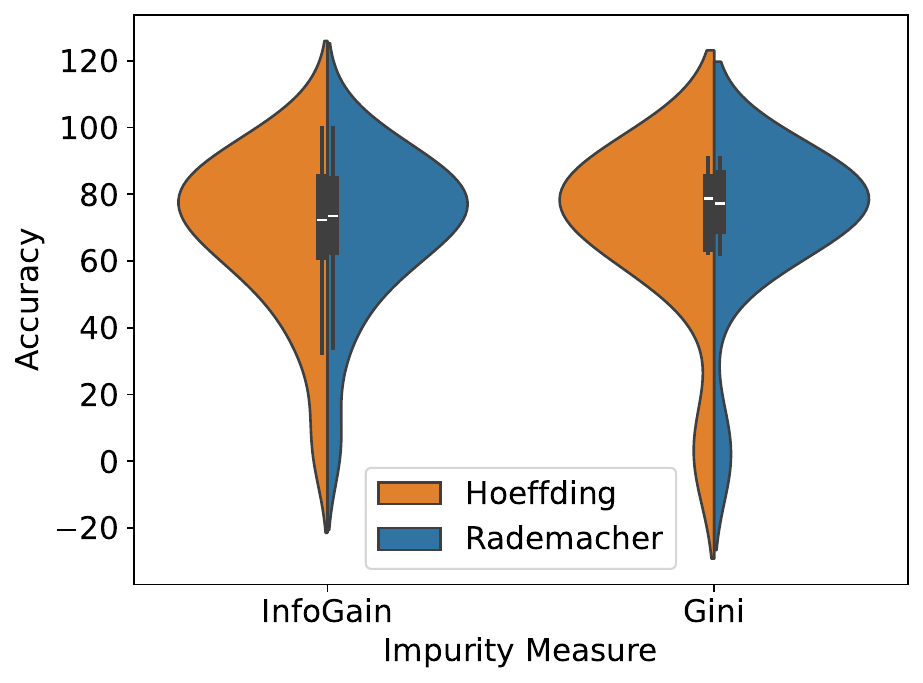}
        \caption{Accuracy.}
     \end{subfigure}
    \begin{subfigure}{0.48\linewidth}
        \centering
        \includegraphics[width=\linewidth]{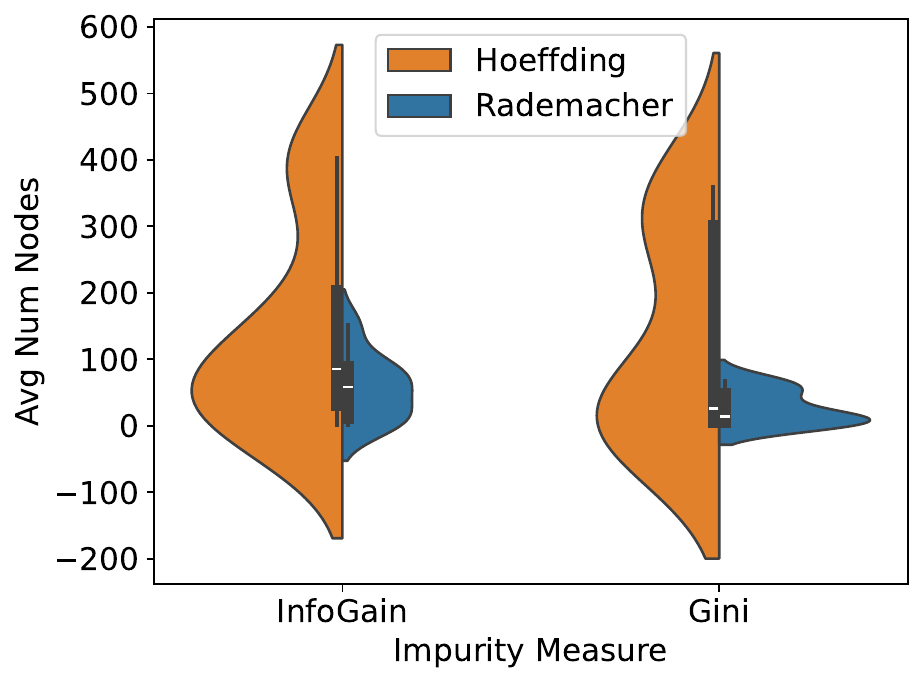}
        \caption{Tree size.}
     \end{subfigure}     
    \caption{Impurity measurement: Information gain (InfoGain) vs. Gini impurity (Gini).}
    \label{fig:ablationstudy-impurity}
\end{figure}
As online decision trees expose several hyperparameters, we analyze the robustness of our findings in three ablation studies.
First, we focus on two key choices that directly affect the splitting behavior: the impurity measure (information gain or Gini index) and the tree strategy (vanilla or adaptive structure, i.e., HAT).
Figs. \ref{fig:ablationstudy-impurity} and \ref{fig:ablationstudy-strategy} examine the accuracy and average number of nodes across all data streams using two different impurity measurements and tree strategies, respectively.
Accuracy under Gini index is comparable to that obtained with information gain. However, differences emerge in tree structure. Rademacher trees become slightly flatter, while trees produced by Hoeffding splitting tend to grow deeper (cf. Fig. \ref{fig:ablationstudy-impurity}).
For adaptive trees (or HAT) with different split triggers, we observe the same trends as in \nameref{subsec:singletree} section: Rademacher tree consistently produces smaller trees while maintaining comparable accuracy (cf. Fig. \ref{fig:ablationstudy-strategy} in the appendix).
\begin{figure}
    \centering
    \includegraphics[width=0.8\linewidth]{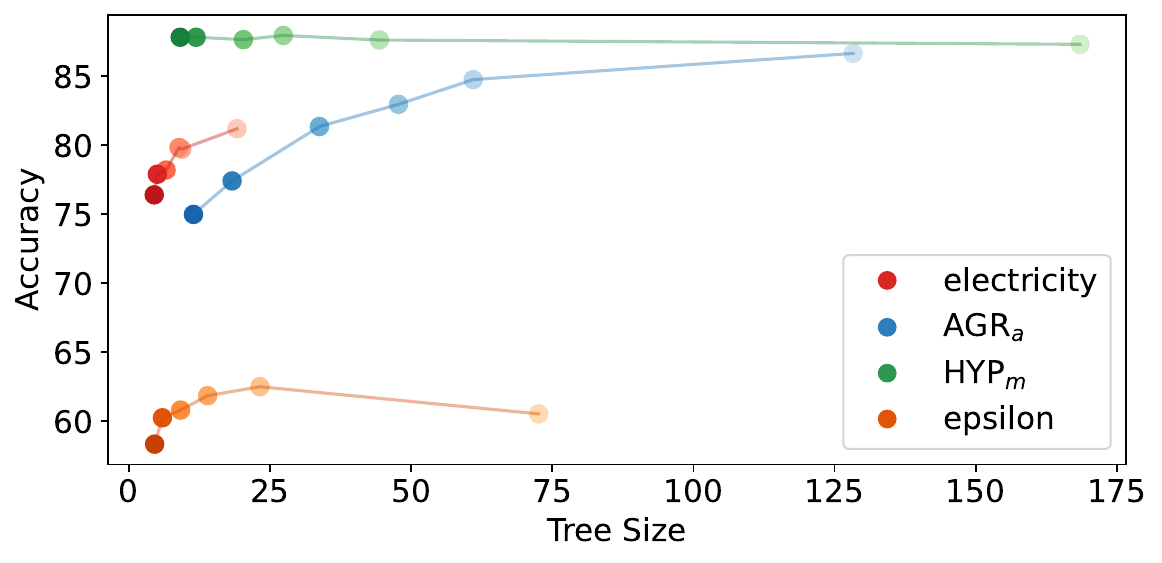}
    \caption{Performance-complexity trade-off for four data streams. Each color denotes a different dataset, while progressively darker shades correspond to increasing regularization values $C\in \{1, 5, 10, 20, 50, 100 \}$ of Rademacher trees. Points belonging to the same dataset are connected to illustrate the evolution of performance and complexity as $C$ increases.}
    \label{fig:ablationstudyRadeC}
\end{figure}
To complete the ablation study, we investigate the influence of the hyperparameter $C$, which controls the regularization of tree complexity (Fig. \ref{fig:ablationstudyRadeC}).
Larger values of $C$ (darker shades in Fig. \ref{fig:ablationstudyRadeC}) increase the contribution of $\hat{\mathcal{R}}$, thereby reducing the relative weight of the loss term $L_S$. As tree size increases, i.e., as the number of internal nodes $n$ grows, $\hat{\mathcal{R}}(A') > \hat{\mathcal{R}}(A'_{\text{split}})$.
This behavior is clearly reflected in our results: higher values of $C$ lead to fewer splits and consequently smaller trees. Nevertheless, larger trees typically yield higher accuracy.

\subsection{Ensemble}
\begin{figure}[t]
    \centering
    \begin{subfigure}{0.48\linewidth}
        \centering
        \includegraphics[width=\linewidth]{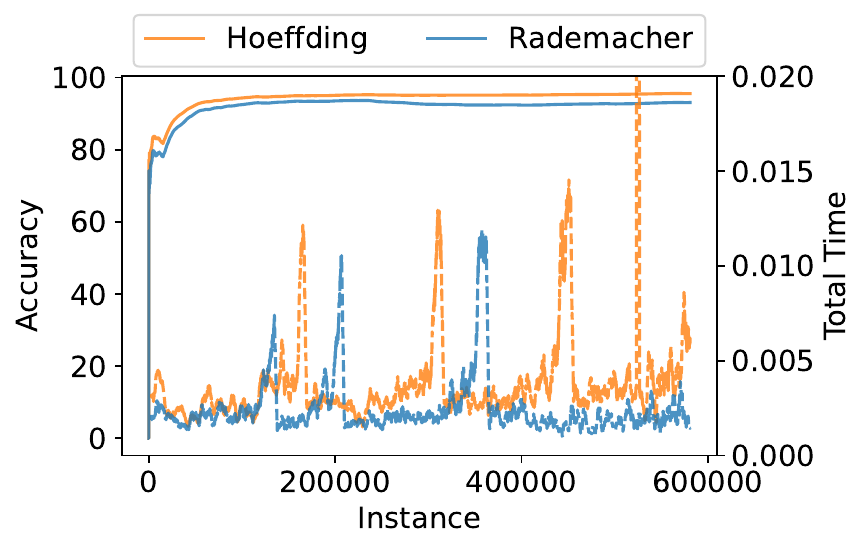}
        \caption{Covtype}
     \end{subfigure}
    \begin{subfigure}{0.48\linewidth}
        \centering
        \includegraphics[width=\linewidth]{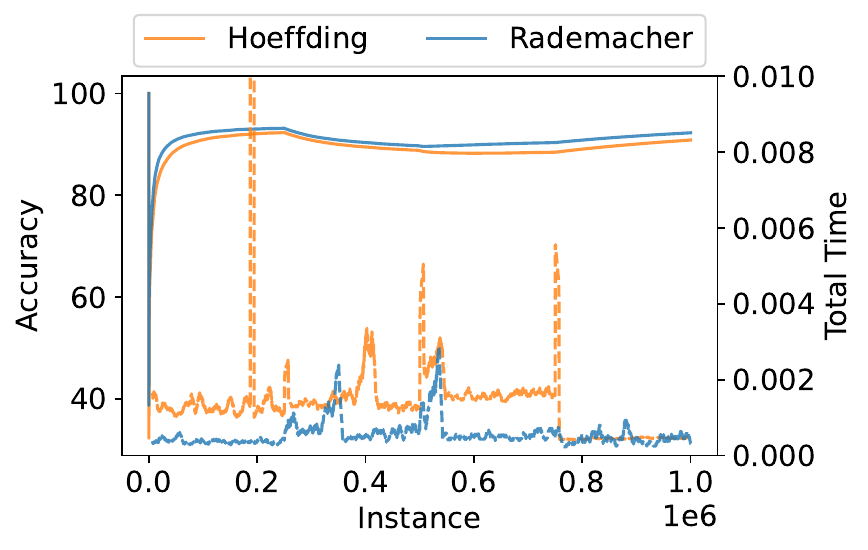}
        \caption{AGR$_a$}
     \end{subfigure}
    \caption{Ensemble evaluation of the data streams (a) Covtype, and (b) AGR$_a$. Accuracy (\%, solid lines) and total time (ms, dashed lines), i.e., prediction and training, are shown over time. Results for continuous drift (HYP$_m$) are provided in Fig. \ref{fig:ensembles_additional} in the appendix.
    }
    \label{fig:ensembles}
\end{figure}
Decision trees are a common choice for base learners in ensemble learning. To conclude our experiments, we evaluated streaming random patches \cite{SRP2019} with base learners Hoeffding tree and Rademacher tree, and an ensemble size of $50$. 
We used the default hyperparameter setting for HT, i.e., grace period $50$ and confidence $0.01$, as proposed and analyzed in the original paper. 
The results for ORT in Fig. \ref{fig:ensembles} as a base learner further reinforce the conclusion that online Rademacher trees should be preferred over Hoeffding trees, as they yield lower model complexity, faster runtimes, and better predictive performance. Further results can be found in Table \ref{tab:ensemble_total_time} in the appendix.

\section{Conclusion}\label{sec:conclusion}
We studied excessive tree growth in online decision trees and proposed Online Rademacher Trees (ORT) to improve split decisions.
ORT provides a data-dependent estimate of the expected generalization error and triggers a split only when the corresponding bound decreases, yielding a principled, complexity-aware criterion for structural growth.
Our estimator $\hat{\mathcal{R}}$ does not depend directly on the observed input values $x_1, x_2, \ldots$, but on aggregate data characteristics, namely the number of observed instances and features.
Across 18 streams, ORT achieves the best accuracy under a fixed node budget while producing smaller, faster trees at comparable accuracy, making it a preferable choice under size, latency, or transparency constraints.

\appendix

\section*{Acknowledgments}
The research in this paper was supported by the ``TOPML: Trading Off Non-Functional Properties of Machine Learning'' project funded by Carl Zeiss Foundation, grant number P2021-02-014.
Part of this research has been funded by the Federal Ministry of Research, Technology and Space of Germany and the state of North Rhine-Westphalia as part of the Lamarr Institute for Machine Learning and Artificial Intelligence.

\bibliography{aaai2027}


\clearpage
\section{Further Preliminaries}
For completeness, we describe the general online tree learning procedure and several split-selection criteria, with particular emphasis on Hoeffding-based splitting.
\begin{algorithm}[ht]
    \caption{Online Tree Algorithm}
    \label{alg:incrementalTree}
        \begin{algorithmic}[1]
        \State Initialize tree $T$ with a single root leaf
            \For{each incoming example $(x_t, y_t)$ in stream}
                \State $\hat y_t \gets T.\text{predict}(x_t)$ \algorithmiccomment{Prediction for evaluation}
                \State $l \gets T.\text{get\_leaf}(x_t)$
                \State $l.\text{update\_leaf}(x_t,y_t)$ \algorithmiccomment{Update sufficient statistics} 
                \State $s^* \gets T.\text{bestSplit(l)}$ \algorithmiccomment{Evaluate split at leaf $l$}
                \If{T.shouldSplit($s^*$)}
                    \State Split $l$ on $s^*$
                \EndIf
            \EndFor
        \end{algorithmic}
\end{algorithm}
Algorithm \ref{alg:incrementalTree} outlines a general online decision tree learner.
The tree is initialized with a single root leaf (line~1). For each incoming example $(x_t,y_t)$, the current tree first predicts $\hat{y}_t$ before observing the label, enabling prequential evaluation (line~3). The instance $x_t$ is then routed to its corresponding leaf $l$ (line~4), whose sufficient statistics are updated using $(x_t,y_t)$ (line~5). Based on these statistics, the algorithm identifies the best candidate split $s^*$ at $l$ (line~6). A method-specific splitting criterion then determines whether the available evidence is sufficient to replace the leaf with an internal decision node (lines~7--9). Repeating this procedure allows the tree to grow incrementally without storing or retraining on the complete data stream.

As described in \nameref{sec:experiments} section, \texttt{shouldSplit} can implement the following strategies: Random$_{p_r}$ splits with probability $p_r$ after each new sample; Interval$_i$ splits after exactly $i$ samples; Performance$_{p_p}$ splits when the estimated post-split error is sufficiently lower than the leaf error, or with probability $p_p$; and McDiarmid$_{c_m}$ and Hoeffding$_{c_h}$ apply the corresponding concentration bounds with confidence parameters $c_m$ and $c_h$.

\begin{algorithm}[t]
    \caption{ShouldSplit (according to Hoeffding \cite{Domingos2000})}
    \label{alg:shouldSplit}
        \begin{algorithmic}[1]
            \State {\bfseries Input:} Tree $T$, confidence $c_h$
            \If{the examples seen so far at $l$ are not all of the same class}
                \State Compute $\bar{G}_l(X_i)$ for each attribute $X_i\in X_l - \{X_{\emptyset}\}$ using $l$'s statistics
                \State Let $X_a$ be the attribute with highest $\bar{G}_l$
                \State Let $X_b$ be the attribute with second-highest $\bar{G}_l$
                \State Compute $\epsilon = \sqrt{\frac{R^2 \ln{(1/c_h})}{2N_l}}$
                \If{$\bar{G}_l(X_a) - \bar{G}_l(X_b) > \epsilon$ and $X_a \neq X_{\emptyset}$}
                    \State \textbf{Return} True
                \EndIf
            \EndIf
            \State \textbf{Return} False
        \end{algorithmic}
\end{algorithm}
Algorithm \ref{alg:shouldSplit} applies the standard Hoeffding splitting rule at leaf $l$. 
If the observed class distribution at $l$ is not pure (line 2), it ranks all candidate attributes by their estimated split merit $\bar{G}_l$, such as information gain or Gini index (lines 3--5).
It then computes the Hoeffding threshold $\epsilon$ from the merit range $R$, confidence $c_h$, and the number of observations $N_l$ of $l$ (line 6).
A split is performed only if the merit gap between the best and second-best attributes exceeds $\epsilon$ and the best candidate is not the null split $X_{\emptyset}$ (line 7), thereby preventing unsupported tree growth.

\subsection{Empirical Risk after Candidate Split}
The main algorithm uses the relaxed estimate of the post-split empirical risk $ L_{S'}^{\text{relax}}(f_{T'})$ in line 12 of Algorithm \ref{alg:ort}.
This section first derives the exact empirical risk after a candidate split and then shows how it leads to the relaxed estimate used in the algorithm.
\begin{lemma}\label{appendix:lemma:exactempiricalrisk}
    The empirical risk after splitting can be written as
    \begin{align*}
        L_{S'}(f_{T'}) = L_{S'}(f_T) + \frac{N_l}{m'} \Delta L_{S'}(f_{T'}).
    \end{align*}
\end{lemma}
\begin{proof}
    We first define the empirical loss of $T$ on $S'$, then derive the loss after the candidate split, and finally express the resulting change in terms of the leaf-level losses.
    By definition, the empirical loss of the unchanged tree $T$ on $S'$ is
    \begin{align*}
        L_{S'}(f_T) = \frac{1}{m'}\sum_{z_i \in S'} L(f_T, z_i),
    \end{align*}
    which is the average of the error of $f_T$ on every sample in $S'$.
    We can partition the sum into samples outside and inside of $l$, which yields
    \begin{align}\label{eq:appendix:emp_loss_partition}
        L_{S'}(f_T) = \frac{1}{m'} \left( \sum_{z_i \in S' \setminus S_l} L(f_T, z_i) + \sum_{z_i \in S_l} L(f_T, z_i)  \right),
    \end{align}
    where $S_l= \left(z_i \in S' \mid z_i \text{ distributed to } l \right)$.
    For compactness, define
    \begin{align*}
        A &:= \sum_{z_i \in S' \setminus S_l} L(f_T, z_i), \text{and} \\
        B &:= \sum_{z_i \in S_l} L(f_T, z_i).
    \end{align*}
    The candidate split produces the tree $T'$, whose empirical risk is
    \begin{align*}
        L_{S'}(f_{T'}) = \frac{1}{m'}\sum_{z_i \in S'} L(f_{T'}, z_i).
    \end{align*}
    Partition again like in Eq. \ref{eq:appendix:emp_loss_partition} results in
    \begin{align*}
        L_{S'}(f_{T'}) &= \frac{1}{m'} \left( \sum_{z_i \in S' \setminus S_l} L(f_T, z_i) + \sum_{z_i \in S_l} L(f_{T'}, z_i) \right) \\
        &= \frac{1}{m'} \left( A + \sum_{z_i \in S_l} L(f_{T'}, z_i) \right).
    \end{align*}
    The first term in $L_{S'}(f_{T'})$ remains unchanged because the split does not affect predictions outside the leaf $l$.
    Again, for compactness, we define
    \begin{align*}
        B':= \sum_{z_i \in S_l} L(f_{T'}, z_i)
    \end{align*}
    and it follows that $L_{S'}(f_{T'}) = \frac{A + B'}{m'}$.
    We can state
    \begin{align}\label{eq:appendix:emp_loss_after_split}
        L_{S'}(f_{T'}) &= \frac{A + B'}{m'} = \frac{A + B + B' - B}{m'} \nonumber \\
        &= L_{S'}(f_T) + \frac{B' - B}{m'}.
    \end{align}
    $B'$ and $B$ consider only the samples routed to $l$, namely $N_l$, so we can write the mean loss within $l$ as
    \begin{align*}
        L_{S', \text{leaf}}(f_T) = \frac{1}{N_l} \sum_{z_i \in S_l} L(f_T, z_i) = \frac{1}{N_l} B,
    \end{align*}
    and similarly the candidate mean loss after splitting as
    \begin{align*}
        L_{S', \text{split}} (f_{T'}) = \frac{1}{N_l} \sum_{z_i \in S_l}L(f_{T'} , z_i) = \frac{1}{N_l} B'.
    \end{align*}
    Hence,
    \begin{align*}
        B' - B &= N_l \left( L_{S', \text{split}}(f_{T'}) -  L_{S', \text{leaf}}(f_T)  \right) \\
        &= N_l \Delta L_{S'}(f_{T'}).
    \end{align*}
    Finally, substituting these terms into Eq. \ref{eq:appendix:emp_loss_after_split} yields
    \begin{align*}
        L_{S'}(f_{T'}) = L_{S'}(f_T) + \frac{N_l}{m'}\Delta L_{S'}(f_{T'}).
    \end{align*}
\end{proof}

We recall from Algorithm \ref{alg:ort} (line 15) that a split is accepted if $B_{\text{split}} < B_{\text{curr}}$, i.e.,
\begin{align*}
    L_{S'}^{\text{relax}}(f_{T'}) + 2\hat{\mathcal{R}}(A'_{\text{split}}) < L_{S'}(f_{T}) + 2\hat{\mathcal{R}}(A').
\end{align*}
The corresponding strict comparison using the exact post-split empirical risk,
\begin{align*}
    L_{S'}(f_{T'}) + 2\hat{\mathcal{R}}(A'_{\text{split}}) < L_{S'}(f_{T}) + 2\hat{\mathcal{R}}(A'),
\end{align*}
can be overly conservative because $L_{S'}(f_{T'})$ is estimated from online sufficient statistics and may be noisy. 
We therefore allow some tolerance in the split decision, making it more optimistic for leaves that affect a larger share of the observed samples.
To control the degree of this relaxation, we introduce $\lambda\geq 0$ and define the adaptive growth tolerance
\begin{align}
    \label{eq:adaptive_split_tolerance}
    \tau_l(\lambda) := \lambda \frac{N_l}{m'} L_{S'}(f_{T}).
\end{align}
We accept the candidate split if
\begin{align}\label{eq:appendix:finalsplitformula}
    L_{S'}(f_{T'}) + 2\hat{\mathcal{R}}(A'_{\text{split}}) - \tau_l(\lambda) < B_{\text{curr}}.
\end{align}
Substituting the definition of $\tau_l(\lambda)$ gives
\begin{align*}
    L_{S'}(f_{T'}) + 2\hat{\mathcal{R}}(A'_{\text{split}}) - \lambda \frac{N_l}{m'} L_{S'}(f_{T}) < B_{\text{curr}}.
\end{align*}
Using the exact post-split loss decomposition from Lemma~\ref{appendix:lemma:exactempiricalrisk} yields
\begin{align*}
    &\left( 1-\frac{\lambda N_l}{m'} \right) L_{S'}(f_T) + \frac{N_l}{m'} \Delta L_{S'}(f_{T'}) + 2\hat{\mathcal{R}}(A'_{\text{split}}) \\
    &\hspace{2cm} < B_{\text{curr}}.
\end{align*}

Note that, as the tree grows over time, a leaf typically contains only a small fraction of all observed samples, i.e., $N_l \ll m'$. Hence, for moderate values of $\lambda$, the factor $\frac{m'- \lambda N_l}{m'}$ remains close to $1$.
The relaxed criterion therefore deviates only slightly from the strict bound comparison for small leaves, while allowing more flexibility when a candidate leaf represents a larger share of the observed data. 
Rather than requiring every accepted split to strictly decrease the estimated bound, it permits Rademacher-regularized growth within a tolerance that depends on the current empirical error and the support of the candidate leaf.
The parameter $\lambda$ controls the degree of this relaxation: $\lambda=0$ yields to the strict split test from Eq. \ref{eq:finalsplitformula}, whereas larger values allow more structural growth when the empirical error is high, and the candidate leaf contains a substantial fraction of the observed samples.
Conversely, the tolerance decreases for rarely visited leaves and as the empirical error approaches zero.

For $\lambda=1$, this relaxed condition reduces exactly to the split criterion used in Algorithm~\ref{alg:ort}. 
In this case, the loss-dependent part can be written as
\begin{align*}
    L_{S'}^{\text{relax}}(f_{T'}) = \frac{m' - N_l}{m'} L_{S'}(f_T) + \frac{N_l}{m'} \Delta L_{S'}(f_{T'}).
\end{align*}
The following lemma relates this relaxed quantity to the exact post-split empirical risk.
\begin{lemma}
    Assuming a nonnegative loss, the relaxed post-split risk is an optimistic approximation of the exact empirical risk:
    \begin{align*}
        L_{S'}(f_{T'}) \geq \frac{m'-N_l}{m'} L_{S'}(f_{T}) + \frac{N_l}{m'} \Delta L_{S'}(f_{T'}).
    \end{align*}
\end{lemma}
\begin{proof}
    Since the empirical loss is nonnegative and $0 \geq \left( m'-N_l \right)/m' \geq 1$ with $N_l < m'$, scaling $L_{S'}(f_{T})$ by $\left( m'-N_l \right)/m'$ cannot increase it. Hence,
    \begin{align*}
        L_{S'}(f_{T'}) &= L_{S'}(f_{T}) + \frac{N_l}{m'} \Delta L_{S'}(f_{T'})\\
        &\geq \frac{m'-N_l}{m'} L_{S'}(f_{T}) + \frac{N_l}{m'} \Delta L_{S'}(f_{T'}).
    \end{align*}
\end{proof}

\begin{figure}[t]
    \centering
    \includegraphics[width=0.8\linewidth]{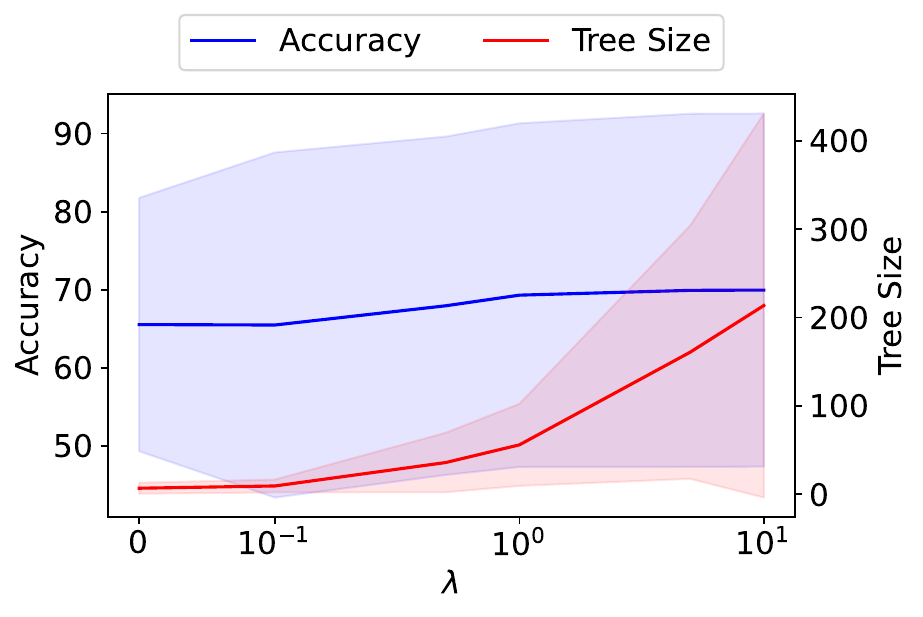}
    \caption{Ablation study across all 18 data streams. The lines show mean values, while the shaded regions indicate the standard deviation. The x-axis uses a symmetric logarithmic scale. The blue line represents predictive accuracy, and the red line represents tree size, measured by the number of nodes.}
    \label{fig:appendix:ablation_lambda}
\end{figure}
Based on the ablation study in Fig. \ref{fig:appendix:ablation_lambda}, we set $\lambda = 1$ in all experiments.
This value provides a favorable trade-off between predictive performance and model complexity, maintaining high mean accuracy across the datasets while producing comparatively small trees.

\subsection{Split Process of ORT}
\begin{figure*}[h]
    \centering
    \includegraphics[]{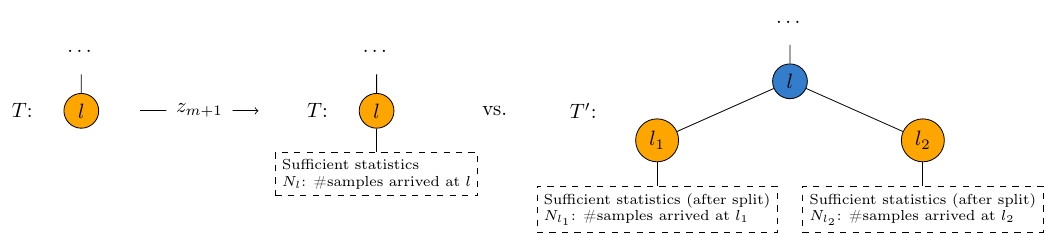}
    \caption{Scenarios of not splitting vs. splitting after a new data item $z_{m+1}$ arrives at a leaf node $l$: The training data $S$ becomes $S'=(z_1,\dots, z_{m+1})$ after the arrival of $z_{m+1}$, and we analyze $L_{S'}(f_T)$ and $\mathcal{R}(A')$ in case of not splitting on $T$, and $L_{S'}(f_{T'})$ and $\mathcal{R}(A'_{\text{split}})$ in case of splitting on $l$. If the estimation on generalization error improves in case of splitting, then we split on $l$.}
    \label{fig:splitscenario}
\end{figure*}
Figure~\ref{fig:splitscenario} illustrates the evaluation process after the arrival of $z_{m+1}$. It shows how the current leaf and its candidate split are compared to determine whether the split should be performed.

\subsection{Example of Splitting in Algorithm \ref{alg:ort}}
To illustrate Algorithm \ref{alg:ort}, consider a tree with two internal nodes ($n=2$), regularization parameter $C=5$, $d=2$ features, and $m=1000$ observed instances. 

We analyze the Hoeffding-based splitting step in line 10 of Algorithm \ref{alg:ort}. At leaf $l$, the split merits $\bar{G}(X_a)$ and $\bar{G}(X_b)$ (e.g., information gain) are computed for the two candidate attributes (here: $a$, $b$). 
Let $\bar{G}(X_a)=0.75$ and $\bar{G}(X_b)=0.5$.
Assume that $l$ has observed $N_l=300$ instances and that information gain is used with two classes, giving $R=\log_2(2)=1$. For confidence $c_h=10^{-6}$, the Hoeffding test in line 7 of Algorithm \ref{alg:shouldSplit} is satisfied when $\bar{G}(X_a)-\bar{G}(X_b)>\epsilon$. 
We compute $\epsilon$ based on line 6 in Algorithm \ref{alg:shouldSplit} as $\epsilon = \sqrt{\frac{1 \cdot \ln(1/c_h)}{2N_l}} \approx 0.152$.
Since $0.25 > 0.152$, the Hoeffding tree splits $l$ on the best attribute, $a$.

To illustrate lines 11--16 of Algorithm \ref{alg:ort}, consider the following example. 
Assume that the current empirical error is $L_{S'}(f_T)=0.5$, updated with each incoming example in line 6.
\begin{enumerate}[label=\textbf{(\arabic*)}, leftmargin=*]
\item \textbf{Empirical risk estimation.} First, we estimate the empirical risk after splitting the current leaf $l$. For this, we compute the local loss change $\Delta L_{S'}(f_{T'})$ using Eq.~\ref{eq:local_loss_improvement}, which compares the loss before and after splitting $l$. Suppose $L_{S',\text{leaf}}(f_T)=0.8$ and the candidate split yields $L_{S',\text{split}}(f_{T'})=0.1$ according to Eq. \ref{eq:split_leaf_risk}. Then,
\begin{align*}
    \Delta L_{S'}(f_{T'})=0.1-0.8=-0.7,
\end{align*}
indicating a substantial local reduction in empirical loss.
We now combine these quantities to compute the relaxed empirical risk after splitting (line 12, Algorithm \ref{alg:ort}):
\begin{align*}
     L_{S'}^{\text{relax}}(f_{T'}) &= \underbrace{\frac{m-N_l}{m'} L_{S}(f_{T})}_{\text{remaining tree contribution}} + \underbrace{\frac{N_l}{m'} \Delta L_{S'}(f_{T'})}_{\text{local split contribution}} \\
     &= 0.7 \cdot 0.5 + 0.3 \cdot \left(-0.7 \right)\\
     &= 0.14.
\end{align*}
Recall that leaf $l$ has observed 300 instances, while the remaining 700 are distributed across the other leaves of the tree.
\item \textbf{Asymptotic Rademacher.} Next, we compute the asymptotic Rademacher complexity estimates in line 13: one for the current tree,
\begin{align*}
    \hat{\mathcal{R}}(A') &= \sqrt{\frac{ 2Cn \log{(nd)} \ln{(m)}}{m}} \\
        &= \sqrt{\frac{4 \cdot 5 \cdot \log{(4)}\ln{(1000)}}{1000}} \\
        &\approx 0.438,
\end{align*}
and one for the candidate tree after splitting,
\begin{align*}
    \hat{\mathcal{R}}(A'_{\text{split}}) &= \sqrt{\frac{2C(n+1) \log{((n+1)d)} \ln{(m)}}{m}}\\
        &= \sqrt{\frac{6 \cdot 5 \cdot \log{(6)}\ln{(1000)}}{1000}} \\
        &\approx 0.609.
\end{align*}
\item \textbf{Generalization bound.} From the quantities computed above, we then evaluate the generalization bound estimates in line 14 for the current tree and the candidate split, respectively:
\begin{align*}
    B_{\text{curr}} &= L_{S}(f_T) + 2\hat{\mathcal{R}}(A') \\
        &= 0.5 + 0.876 = 1.376
\end{align*}
and
\begin{align*}
    B_{\text{split}} &= L_{S'}^{\text{relax}}(f_{T'}) + 2\hat{\mathcal{R}}(A'_{\text{split}}) - \epsilon \\
        &= 0.14 + 1.219 = 1.359,
\end{align*}
with $\epsilon = 0$.
\item \textbf{Split decision.} Finally, the estimated generalization bound decreases after splitting, i.e., $B_{\text{split}}<B_{\text{curr}}$, so leaf $l$ is split (lines 15--16).
\end{enumerate}
The split decision depends on $C$, $n$, $d$, and $m$ through the estimate $\hat{\mathcal{R}}$. It also depends on the local loss improvement. For example, if splitting $l$ yields only $\Delta L_{S'}(f_{T'})=-0.4$, then $B_{\text{split}} = 1.448 > 1.376 = B_{\text{curr}}$, and the leaf is not split.

\section{Additional Experiments}\label{appendix:experiments}
We performed several more experiments with more explanations.
\subsection{Data Availability}
First, the statistics according to the datasets used in our work are summarized in Table \ref{table:datasets}.
\begin{table}[h]
    \caption{Dataset properties. The data type is denoted as follows: (\textbf{D})rifts, (\textbf{R})eal-world, (\textbf{S})ynthetic.}
    \centering
    \resizebox{\linewidth}{!}{
    \begin{tabular}{l  l l  l l l l}
        \toprule
        Name & Type & Instances & Features & \# Classes & \multicolumn{2}{c}{Class distribution} \\
        & &&&& max(\%) & min(\%) \\
        \midrule
        airlines & R &  539382 & 7 & 2 & 55.46 & 44.54 \\
        electricity & R & 45310 & 8 & 2 & 57.55 & 42.45 \\
        WISDM & R & 5417 & 45 & 6 & 38.43 & 4.53 \\
        covtype & R & 581010 & 54 & 7 & 48.76 & 0.47 \\
        nomao & R & 34464 & 118 & 2 & 71.44 & 28.56 \\
        \midrule
        AGR$_a$ & DS & 1000000 & 9 & 2 & 53.68 & 46.31 \\
        AGR$_g$ & DS & 1000000 & 9 & 2 & 53.68 & 46.31 \\
        RBF$_f$ & DS & 1000000 & 10 & 5 & 30.01 & 9.27 \\
        RBF$_m$ & DS & 1000000 & 10 & 5 & 30.01 & 9.27 \\
        LED$_a$ & DS & 1000000 & 24& 10 & 10.08 & 9.94 \\
        LED$_g$ & DS & 1000000 & 24& 10 & 10.08 & 9.94 \\
        HYP$_f$ & DS & 1000000 & 10 & 2 & 50.01 & 49.99 \\
        HYP$_m$ & DS & 1000000 & 10 & 2 & 50.01 & 49.99 \\
        SEA$_r$ & DS & 1000000 & 3 & 2 & 64.24 & 35.76 \\
        \midrule
        epsilon & R & 100000 & 2000 & 2 & 50.04 & 49.96 \\
        gisette & R & 6000 & 5000 & 2 & 50.00 & 50.00 \\
        sector & R & 6412 & 55197 & 105 & 1.25 & 0.15 \\
        poker & R & 1025010 & 10 & 10 & 50.12 & 0.0008 \\
        \bottomrule
    \end{tabular}
    }
    \label{table:datasets}
\end{table}
The Airlines dataset was obtained from Kaggle\footnote{\url{https://www.kaggle.com/api/v1/datasets/download/jimschacko/airlines-dataset-to-predict-a-delay}}, WISDM from the Fordham University repository\footnote{\url{https://www.cis.fordham.edu/wisdm/dataset.php}}, and Nomao from the UCI Machine Learning Repository\footnote{\url{https://archive.ics.uci.edu/dataset/227/nomao}}. 
The synthetic AGR, RBF, LED, HYP, SEA streams were generated with MOA, while Electricity and Covtype were obtained through CapyMOA \cite{gomes2025capymoaefficientmachinelearning}.
Epsilon, introduced for the PASCAL Large Scale Learning Challenge 2008, and the multiclass Sector dataset were obtained from the LIBSVM repository\footnote{\url{https://www.csie.ntu.edu.tw/~cjlin/libsvmtools/datasets/}}. 
Gisette is available from the UCI Machine Learning Repository\footnote{\url{https://archive.ics.uci.edu/dataset/170/gisette}}.
The Poker Hand dataset is available from UCI under DOI~\texttt{10.24432/C5KW38} and at \url{https://archive.ics.uci.edu/ml/datasets/Poker+Hand}.

No preprocessing was applied beyond converting the datasets to the Attribute-Relation File Format (ARFF), a text-based format that stores tabular instances together with attribute metadata, such as feature names, data types, and nominal value domains.
This conversion was required solely because MOA expects datasets in ARFF format.

\subsection{Why is McDiarmid Tree barely splitting?}
We observed that trees grown under the McDiarmid bound for information gain fail to expand, even for relatively small values of the confidence parameter $\delta$. To explain this behavior, we have to examine the bound proposed by Rutkowski et al. \cite{Rutkowski2013}. 
In Theorem~1, the split threshold is defined as
\begin{align}
    \epsilon = C_{\text{Gain}}(K,m) \sqrt{\frac{\ln(1/\delta)}{2m}},
\end{align}
with
\begin{align}
    C_{\text{Gain}}(K,m) = 6(K\log_2(em) + \log_2(2m)) + 2 \log_2(K),
\end{align}
where $K$ denotes the number of classes, $m$ the number of samples, and $1-\delta$ the confidence level.
As in Hoeffding trees, a split is performed when the merit difference between the best and second-best split suggestion exceeds $\epsilon$. However, small-scale examples (notably Example~1 in \cite{Rutkowski2013}) illustrate that $C_{\text{Gain}}(K,m)$ is a large number, yielding excessively large thresholds that only decrease for $m\to \infty$. While this behavior may permit splitting in extremely long streams, we observed that in all of our experimental stream scenarios, the bound effectively prevents any growth.
In contrast, for the Gini index, Rutkowski et al. propose another bound, 
\begin{align}
    \epsilon = 8 \sqrt{\frac{\ln(1/\delta)}{2m}},
\end{align}
which yields substantially smaller thresholds and therefore enables splitting in practice.

\subsection{Further Evaluation on ORT}
\begin{figure*}[t]
    \centering
    \begin{subfigure}{0.48\linewidth}
        \centering
        \includegraphics[width=\linewidth]{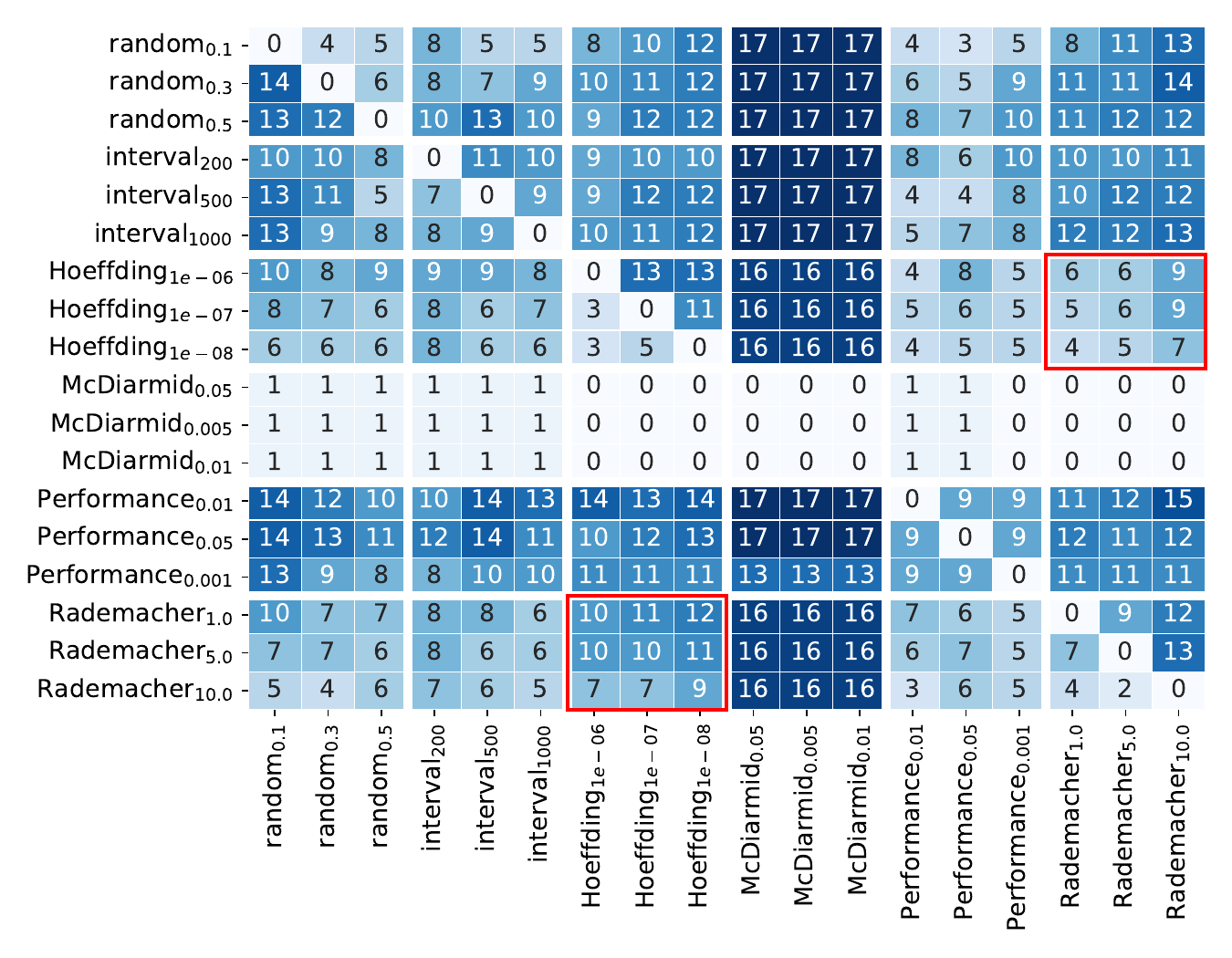}
        \caption{Accuracy}
     \end{subfigure}
    \begin{subfigure}{0.48\linewidth}
        \centering
        \includegraphics[width=\linewidth]{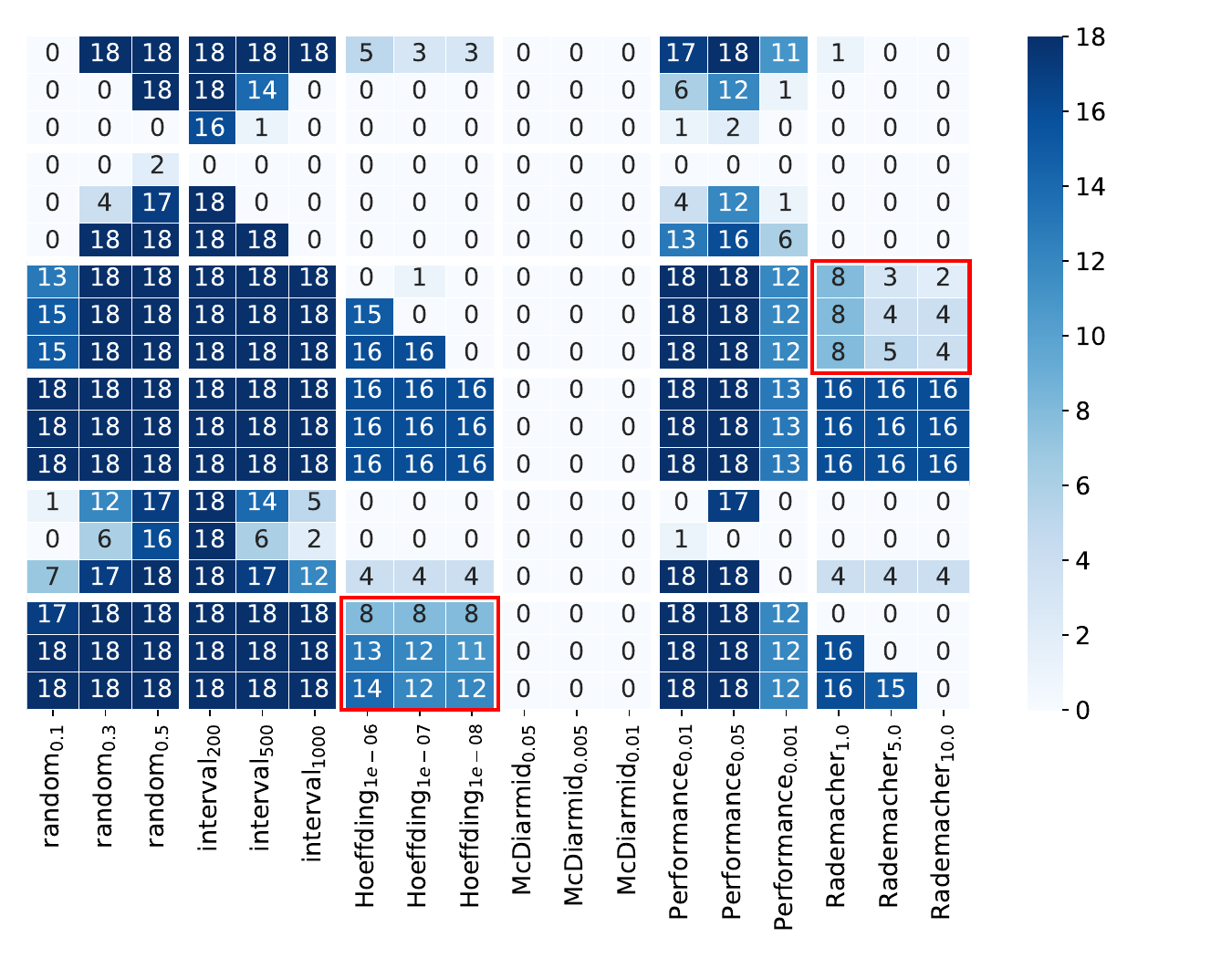}
        \caption{Average number of nodes}
     \end{subfigure}     
    \caption{Number of data streams on which a model (row) has statistically outperformed another (column) based on a paired t-test with significance level $0.05$.}
    \label{fig:significances}
\end{figure*}
The heatmap in Fig. \ref{fig:significances} shows the number of data streams on which one model statistically outperforms another, with darker shades of blue indicating a higher number of statistical wins.
We observe that, in terms of both accuracy and tree size across different hyperparameter settings, Rademacher outperforms Hoeffding (red rectangles) more frequently: in approximately 10 data streams for accuracy and 12 data streams for tree size.
Hyperparameter optimization for data streams is challenging because repeated passes over the data are typically infeasible, and existing approaches often focus on ensemble methods \cite{koebschall2026liftcangreenonline}. Online learners are therefore expected to remain robust under default settings. Nevertheless, we evaluated several configurations (Figure  \ref{fig:significances}) and selected the best overall setting for each method.

\begin{figure*}[ht]
    \centering
    \begin{subfigure}{0.37\linewidth}
        \centering
        \includegraphics[width=\linewidth]{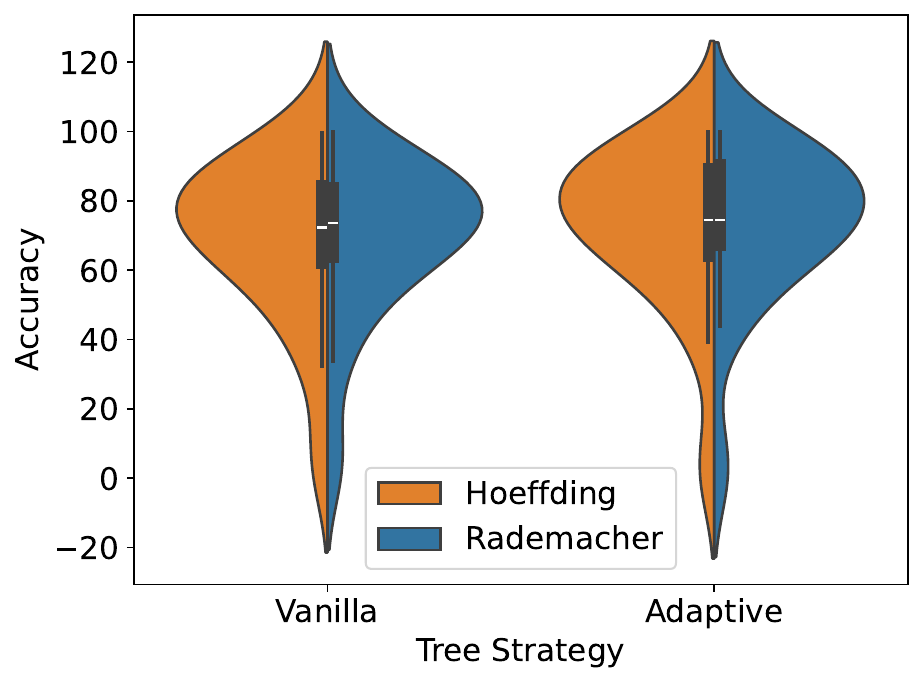}
        \caption{Accuracy.}
     \end{subfigure}
    \begin{subfigure}{0.37\linewidth}
        \centering
        \includegraphics[width=\linewidth]{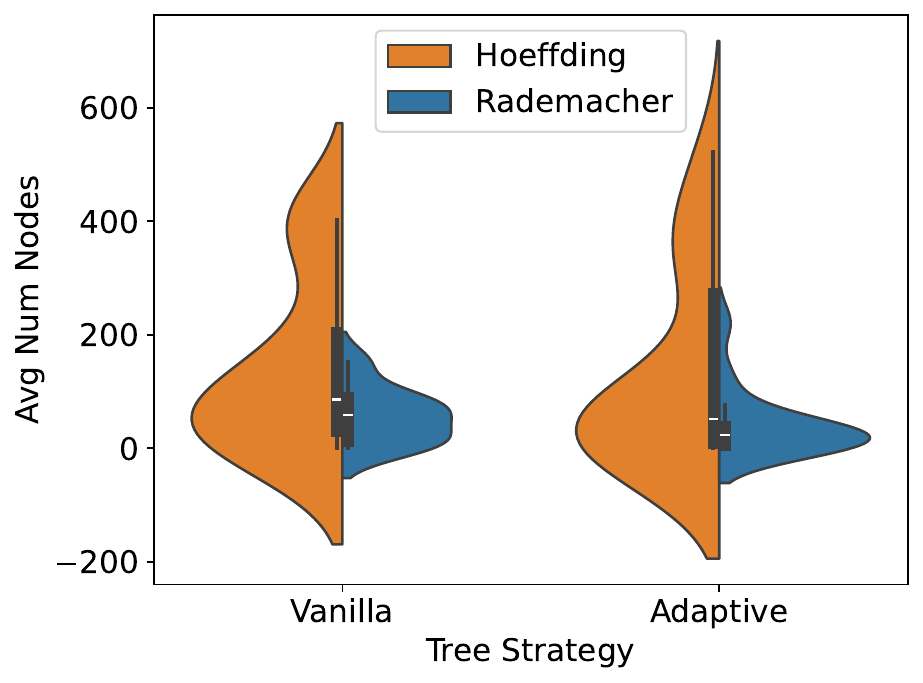}
        \caption{Tree size.}
     \end{subfigure}     
    \caption{Tree strategy: vanilla vs. adaptive.}
    \label{fig:ablationstudy-strategy}
\end{figure*}
Further results on the ablation study in \nameref{subsec:ablationstudy} section are in Figure \ref{fig:ablationstudy-strategy}.
The complete results on the ensemble experiments are summarized in Table~\ref{tab:ensemble_total_time}.
\begin{table*}[h]
    \centering
    \resizebox{0.6\linewidth}{!}{%
        \begin{tabular}{l|ll|ll}
        \toprule
         & \multicolumn{2}{c}{Accuracy} & \multicolumn{2}{c}{Time per Instance} \\
         & Hoeffding & Rademacher & Hoeffding & Rademacher \\
        \midrule
        airlines & 68.389 & \textbf{68.635} & 2.778 & \textbf{1.121} \\
        electricity & \textbf{89.812} & 89.414 & 2.058 & \textbf{0.793} \\
        wisdm & \textbf{85.917} & 84.145 & 4.423 & \textbf{2.691} \\
        covtype & \textbf{95.547} & 93.109 & 4.488 & \textbf{2.780} \\
        nomao & \textbf{97.502} & 96.829 & 4.236 & \textbf{3.096} \\
        \midrule
        Mean Rank (low dim) &  \textbf{1.200} & 1.800 & 2.000 & \textbf{1.000} \\
        \midrule
        AGR$_a$ & 92.002 & \textbf{92.415} & 1.349 & \textbf{0.645} \\
        AGR$_g$ & 89.474 & \textbf{89.616} & 1.439 & \textbf{0.691} \\
        RBF$_f$ & \textbf{76.238} & 70.002 & 5.604 & \textbf{1.953} \\
        RBF$_m$ & \textbf{86.121} & 85.930 & 2.954 & \textbf{1.371} \\
        LED$_a$ & \textbf{74.033} & 74.011 & 2.199 & \textbf{2.070} \\
        LED$_g$ & 73.208 & \textbf{73.231} & \textbf{2.053} & 2.249 \\
        HYP$_f$ & 90.571 & \textbf{90.809} & 1.971 & \textbf{0.951} \\
        HYP$_m$ & 88.302 & \textbf{89.449} & 1.966 & \textbf{0.688} \\
        \midrule
        Mean Rank (synthetic) & 1.571 & \textbf{1.429} & 1.857 & \textbf{1.143} \\
        \midrule
        epsilon & 50.044 & \textbf{50.191} & 110.022 & \textbf{39.697} \\
        gisette & 78.190 & \textbf{83.150} & 197.399 & \textbf{98.083} \\
        sector & \textbf{4.612} & 4.585 & 33262.312 & \textbf{27252.636} \\
        \midrule
        Mean Rank (high dim) & \textbf{1.500} & \textbf{1.500} & 2.000 & \textbf{1.000} \\
        \midrule
        \midrule
        Mean Rank & \textbf{1.500} & \textbf{1.500} & 2.000 & \textbf{1.000} \\
        \bottomrule
        \end{tabular}
    }
    \caption{Ensemble evaluation of Hoeffding and Rademacher tree as base learner of the ensemble method streaming random patches. The accuracies in \% and average runtimes per instance for prediction and training in ms are reported.}
    \label{tab:ensemble_total_time}
\end{table*}

\begin{figure}[t]
    \centering
        \includegraphics[width=0.8\linewidth]{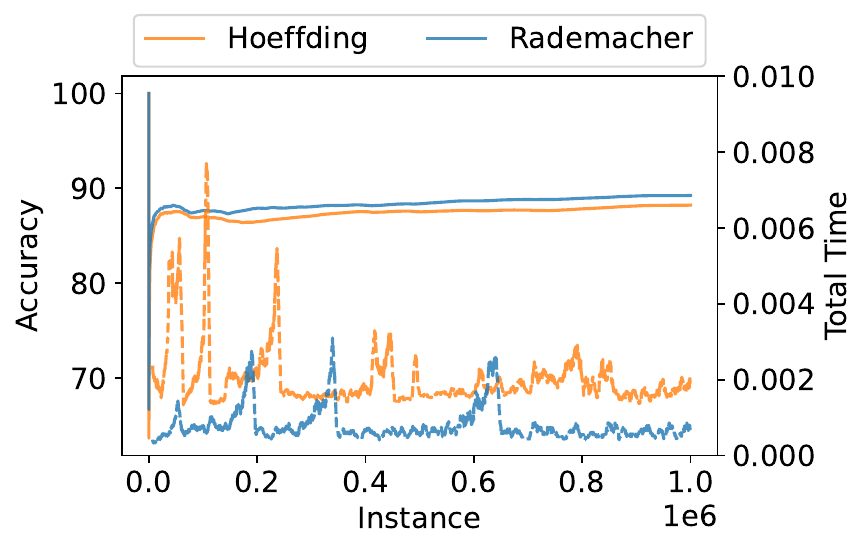}
    \caption{Results for the additional setting complementing Figure~\ref{fig:ensembles} for data stream HYP$_m$.
    }
    \label{fig:ensembles_additional}
\end{figure}
Figure \ref{fig:ensembles_additional} presents the additional setting complementing the results in Figure \ref{fig:ensembles}.
\begin{table*}[]
    \centering
    \resizebox{0.8\linewidth}{!}{%
        \begin{tabular}{llllllll}
            \toprule
             Method & Random & Interval & Hoeffding & McDiarmid & Performance & Regularized & Rademacher \\
             \midrule
            airlines & 31.189 & 30.869 & 31.340 & 25.042 & 31.451 & 28.046 & \textbf{31.846} \\
            electricity & 62.446 & \textbf{63.932} & 59.986 & 42.541 & 42.541 & 53.501 & 58.356 \\
            kdd99 & \textbf{99.942} & 99.930 & 99.519 & 93.060 & 99.932 & 99.592 & 99.801 \\
            wisdm & 68.753 & \textbf{69.507} & 65.652 & 65.652 & 65.652 & 65.652 & 65.652 \\
            covtype & 78.868 & \textbf{81.114} & 68.691 & 40.914 & 76.558 & 51.805 & 65.902 \\
            nomao & 83.693 & \textbf{83.767} & 81.202 & 65.940 & 65.940 & 81.726 & 76.194 \\
             \midrule
            Mean Rank (low dim) & \textbf{2.200} & \textbf{2.200} & 4.200 & 6.500 & 3.700 & 5.400 & 3.800 \\
             \midrule
            AGR$_a$ & 69.768 & 70.423 & 69.786 & 22.736 & \textbf{74.226} & 36.579 & 69.622 \\
            AGR$_g$ & 66.615 & 66.061 & 64.715 & 22.715 & \textbf{71.080} & 36.653 & 61.653 \\
            RBF$_f$ & 17.974 & \textbf{19.728} & 7.616 & 0.632 & 17.390 & 4.363 & 11.016 \\
            RBF$_m$ & 48.851 & \textbf{50.948} & 28.524 & 5.490 & 49.822 & 15.955 & 36.323 \\
            LED$_a$ & 62.527 & 63.328 & 65.591 & 48.849 & \textbf{67.247} & 64.364 & 66.741 \\
            LED$_g$ & 62.871 & 63.095 & 65.169 & 48.912 & \textbf{66.700} & 64.655 & 65.708 \\
            HYP$_f$ & 73.688 & 74.387 & 74.851 & 58.456 & \textbf{80.914} & 68.477 & 73.696 \\
            HYP$_m$ & 72.520 & 72.915 & 73.859 & 69.000 & \textbf{75.438} & 73.634 & 75.245 \\
             \midrule
            Mean Rank (synthetic) & 4.000 & 2.857 & 3.571 & 7.000 & \textbf{1.429} & 5.429 & 3.714 \\
             \midrule
            epsilon & 24.793 & 22.533 & 21.463 & -0.132 & 1.237 & 21.654 & \textbf{24.987} \\
            gisette & \textbf{63.167} & 60.700 & 30.967 & -1.567 & -1.567 & 27.300 & 42.900 \\
            sector & 1.044 & 0.760 & \textbf{4.112} & \textbf{4.112} & \textbf{4.112} & \textbf{4.112} & \textbf{4.112} \\
            poker & \textbf{14.929} & 12.359 & 5.587 & -0.001 & 12.076 & 2.299 & 7.650 \\
             \midrule
            Mean Rank (high dim) & 3.000 & 4.000 & 4.000 & 5.500 & 5.167 & 4.000 & \textbf{2.333} \\
             \midrule
             \midrule
            Mean Rank & 3.167 & \textbf{2.833} & 3.889 & 6.583 & 3.028 & 5.000 & 3.500 \\
            \bottomrule
        \end{tabular}
    }
    \caption{Cohen’s kappa ($\kappa$) across different splitting mechanisms under the information gain criterion, along with the corresponding mean ranks.}
    \label{tab:kappa}
\end{table*}
Finally, to complement the accuracy results in Table \ref{tab:accuracy}, we report Cohen's kappa ($\kappa$) in Table \ref{tab:kappa} across all 18 data streams.

\subsection{Extremely Fast Decision Tree}
Extremely fast decision tree (EFDT) performs splits earlier than vanilla Hoeffding trees and subsequently reevaluates these decisions, potentially replacing or removing subtrees.
This behavior leads to a fundamentally different computational profile compared to online Rademacher trees, as EFDT invests substantial resources in early splitting and repeated reevaluation.
Nevertheless, to provide a fair comparison with modern variants of online decision trees, we include EFDT results in Table~\ref{tab:tableEFDT}. 
Overall, ORT achieves higher accuracy on high-dimensional data streams and consistently produces smaller trees than EFDT across all datasets except poker.
In contrast, EFDT attains higher accuracy on low-dimensional and synthetic streams. This difference reflects the distinct design objectives of the two methods: online Rademacher trees primarily aim to prevent excessive tree growth and runtime overhead while maintaining competitive accuracy, whereas EFDT prioritizes rapid convergence by permitting early, potentially non-confident splits.
Given these differing motivations, the choice between ORT and EFDT should be guided by the requirements of the application.
While Hoeffding tree-based methods remain strong baselines \cite{10.1007/978-3-031-70362-1_3,manapragada2020emergentunspecifiedbehaviorsstreaming} in online learning, our results suggest that aggressive early splitting and deep tree structures may be suboptimal in settings where computational efficiency, transparency, and memory are critical.
\begin{table*}
    \centering
    \resizebox{0.7\linewidth}{!}{%
    \begin{tabular}{l|ll|ll|ll}
        \toprule
         & \multicolumn{2}{c}{Accuracy} & \multicolumn{2}{c}{Tree Size} & \multicolumn{2}{c}{Time per Instance}\\
         & EFDT & Rademacher  & EFDT & Rademacher & EFDT & Rademacher \\
         \midrule
        airlines & 66.823 & \textbf{67.248} & 158.968 & \textbf{90.321} &\textbf{0.156} & 0.211 \\
        electricity & \textbf{83.185} & 79.714 & 48.541 & \textbf{9.359} & 0.053 & \textbf{0.041}\\
        wisdm & \textbf{80.140} & 75.618 & 9.823 & \textbf{1.000} & 0.258 & \textbf{0.100}\\
        covtype & \textbf{84.878} & 78.800 & 432.118 & \textbf{56.198} &0.343 & \textbf{0.057}\\
        nomao & \textbf{95.067} & 90.744 & 24.030 & \textbf{4.631} & 0.282 & \textbf{0.074}\\
        \midrule
        Mean Rank (low dim) &  \textbf{1.200} & 1.800 & 2.000 & \textbf{1.000} & 1.800 & \textbf{1.200} \\
        \midrule
        AGR$_a$ & 82.179 & \textbf{84.754} & 389.650 & \textbf{60.995} & 0.201 & \textbf{0.057}\\
        AGR$_g$ & 80.481 & \textbf{80.703} & 401.510 & \textbf{63.159} & 0.100 & \textbf{0.021}\\
        RBF$_f$ & \textbf{33.947} & 33.933 & 242.672 & \textbf{151.361} & 0.281 & \textbf{0.054} \\
        RBF$_m$ & \textbf{58.738} & 51.112 & 1408.345 & \textbf{151.226} & 0.673 & \textbf{0.057} \\
        LED$_a$ & \textbf{71.287} & 70.067 & 238.164 & \textbf{88.472} & 0.316 & \textbf{0.077} \\
        LED$_g$ & \textbf{71.344} & 69.137 & 240.214 & \textbf{87.057} & 0.161 & \textbf{0.061} \\
        HYP$_f$ & \textbf{90.511} & 86.848 & 535.942 & \textbf{59.975} & 0.114 & \textbf{0.027}\\
        HYP$_m$ & \textbf{87.903} & 87.623 & 683.321 & \textbf{44.373} & 0.119 & \textbf{0.084}\\
        \midrule
        Mean Rank (synthetic) &  \textbf{1.143} & 1.857 & 2.000 & \textbf{1.000} & 2.000 & \textbf{1.000} \\
        \midrule
        epsilon & 61.751 & \textbf{62.496} & 84.243 & \textbf{23.210} & 2.040 & \textbf{0.541}\\
        gisette & \textbf{83.650} & 71.450 & 16.963 & \textbf{2.500} & 6.076 & \textbf{1.692}\\
        sector & 1.357 & \textbf{4.772} & 9.371 & \textbf{1.000} & \textbf{202.279} & 553.325\\
        \midrule
        Mean Rank (high dim) & 1.667 & \textbf{1.333} & 2.000 & \textbf{1.000} & 1.667 & \textbf{1.333} \\
        \midrule
        \midrule
        Mean Rank &  \textbf{1.312} & 1.688 & 1.941 & \textbf{1.056} & 1.875 & \textbf{1.125} \\
        \bottomrule
        \end{tabular}
    }
    \caption{Comparison of our method (Rademacher) and EFDT under accuracy (in \%), average number of nodes (tree size), and average time (in ms) of processing (prediction and training) an instance.}
    \label{tab:tableEFDT}
\end{table*}

\begin{figure*}[t]
    \begin{subfigure}{0.33\linewidth}
        \centering
        \includegraphics[width=\linewidth]{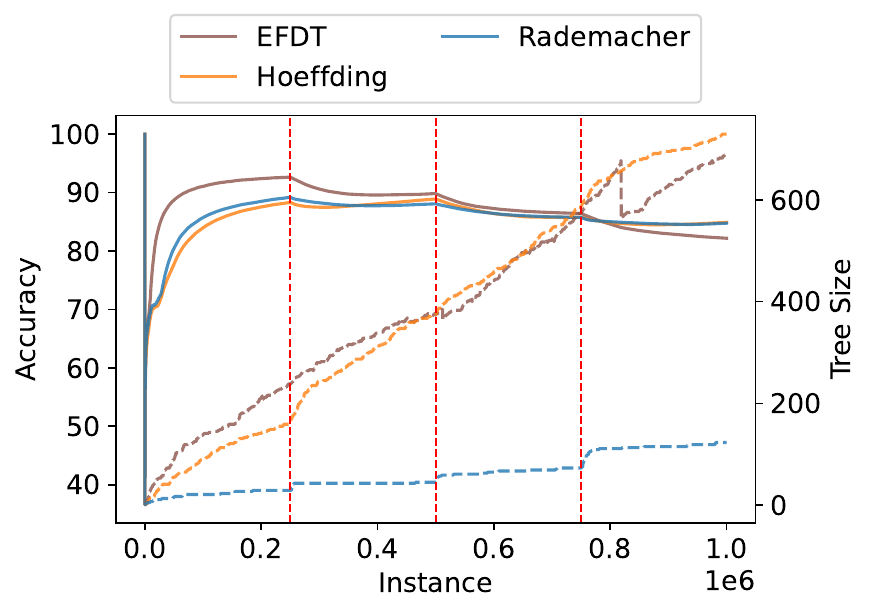}
        \caption{AGR$_a$}
        \label{subfig:agra_appendix}
     \end{subfigure}
    \begin{subfigure}{0.33\linewidth}
        \centering
        \includegraphics[width=\linewidth]{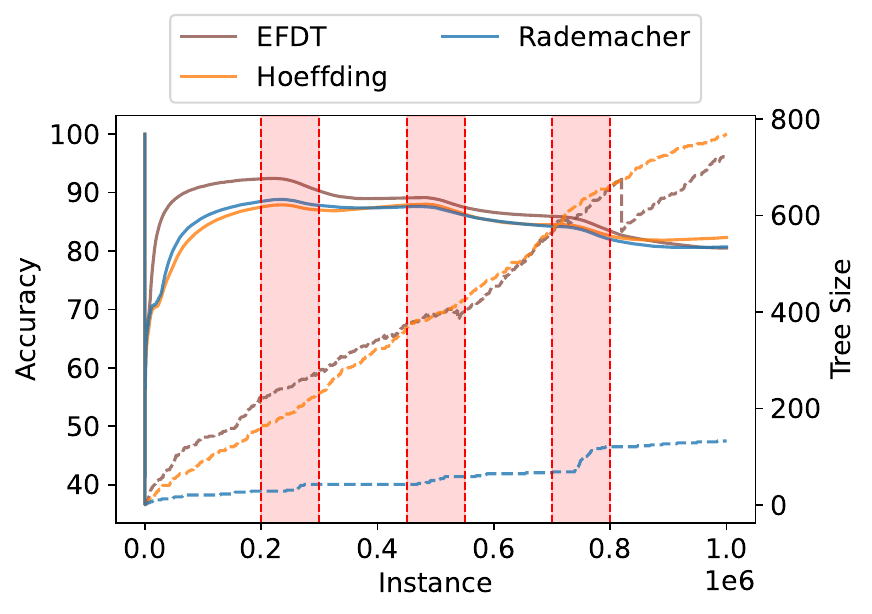}
        \caption{AGR$_g$}
        \label{subfig:agrg_appendix}
     \end{subfigure}
    \begin{subfigure}{0.33\linewidth}
        \centering
        \includegraphics[width=\linewidth]{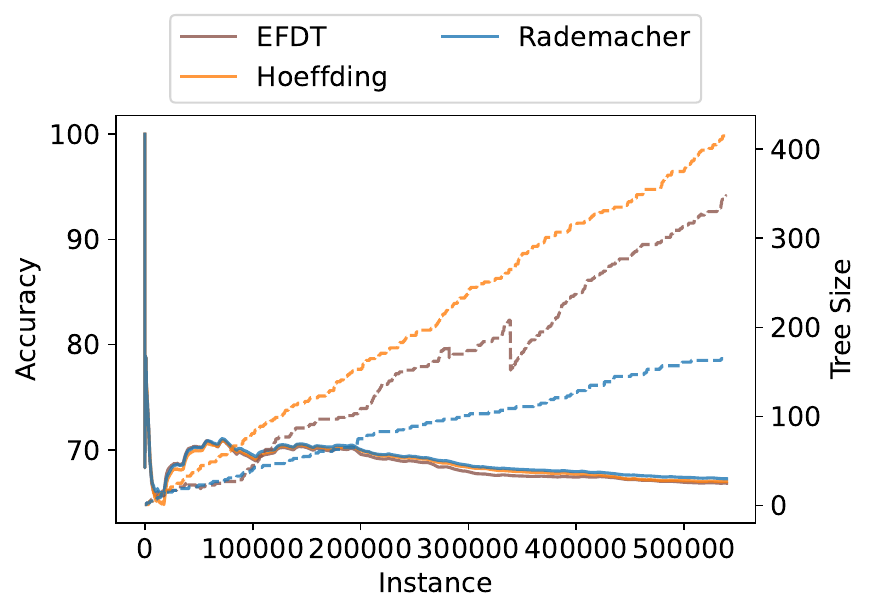}
        \caption{Airlines}
        \label{subfig:airlines_appendix}
     \end{subfigure}
     \caption{Accuracy (\%, solid lines) and tree size, i.e., number of nodes (dashed lines) over time for EFDT, HT and ORT on the data streams (a) $\text{AGR}_a$ with abrupt drift (red vertical dashed lines) (b) AGR$_g$ with gradual drift (red areas), and (c) airlines.}
    \label{fig:agra_appendix}
\end{figure*}

To conclude the experimental analysis, Figure \ref{fig:agra_appendix} illustrates accuracy and tree size over time. While faster model growth can be advantageous in the early stages, it does not yield sustained benefits and ultimately leads to comparable or inferior performance in the long run.

\end{document}